\documentclass[letterpaper]{article}
\usepackage[draft]{aaai2026}
\usepackage{times,helvet,courier}
\usepackage[T1]{fontenc}
\usepackage[utf8]{inputenc}
\usepackage{graphicx}
\usepackage{amsmath,amssymb}
\usepackage{booktabs,array}
\usepackage[table]{xcolor}
\usepackage{url}
\title{Executed Feedback, Verified Fidelity, and Retained Lessons: \\Evaluating Agentic Translation of GEOS Dynamical-Core Routines \\from Fortran to JAX with ATOM-Translate}
\author{Jordan A. Caraballo-Vega\textsuperscript{1*}, Mark L. Carroll\textsuperscript{1},
Jennifer A. Sleeman\textsuperscript{2}, \\Jenelle Millison\textsuperscript{2}, Alexander Chen\textsuperscript{2}, Jian Li\textsuperscript{3}, Roger L. Gill\textsuperscript{3},\\ Glenn S. Tamkin\textsuperscript{3}, Alexander J. Kerr\textsuperscript{3},
Melanie J. Frost\textsuperscript{3}, John L. Schnase\textsuperscript{3}}
\affiliations{
\textsuperscript{1} NASA Goddard Space Flight Center\\
\textsuperscript{2} Johns Hopkins Applied Physics Laboratory\\
\textsuperscript{3} Adnet Systems, Inc.\\
\textsuperscript{*} Corresponding author: jordan.a.caraballo-vega@nasa.gov
}
\makeatletter
\newcommand{\mainsectionlabel}[2]{\begingroup\def\@currentlabel{#2}\label{main:#1}\endgroup}
\makeatother
\begin{document}
\maketitle
\begin{abstract}
Modernizing Earth system model software requires evidence that translated implementations preserve numerical behavior and deliver measured computational gains. This paper presents the first part of a multi-part study of ATOM-Translate, a framework in NASA's Agentic Translation and Orchestration of Models (ATOM) project. We evaluate translation workflows, numerical agreement and performance, and the reuse of lessons from completed tasks. (1) Across 28 trials on five GEOS FV3 dynamical-core tasks, a single agent using numerical repair achieved the same seven-of-seven acceptance as the specialist team, requiring 9 rather than 32 inference calls. This finding motivates matching agent responsibilities to task requirements rather than assuming that additional agents necessarily improve outcomes. (2) In a separate profile-guided test case, performance and acceleration agents used measured profiles to identify optimization opportunities and generate revised JAX translations of the piecewise parabolic method routines \texttt{xppm} and \texttt{yppm}. The resulting implementation passed 1,368 held-out comparisons against compiled Fortran and achieved a minimum $1.526\times$ speedup across the tested larger CPU-tile conditions, while remaining slower on smaller diagnostic tiles. (3) An agent-generated setup lesson reduced inference calls for executing another routine by 50\%, from two to one in each of three guided runs, while a neutral reminder produced no reduction and numerical acceptance remained unchanged. This experiment held the translated code fixed, isolating the benefit to execution setup. Separately, a lesson-review and qualification pathway was implemented and captured a precision recommendation for future evaluation. Each result rests on independently executed evidence, with
provenance linking candidate implementations, evaluations,
and proposed lessons. Together, these findings establish an
initial foundation for agentic scientific software modernization:
combining translation repair, measured optimization, and reusable
guidance with the verification and traceability needed to build
trust in modernized Earth system software.
\end{abstract}

\section*{1. Introduction}\mainsectionlabel{introduction}{1}

Earth system models integrate numerical representations of the atmosphere, ocean, land, cryosphere, and biogeochemical processes. Their continued development requires advances in physical process representation, the integration of observations, numerical methods, and computational capabilities. From a computational perspective, adapting long-lived scientific software to evolving computing architectures presents a significant challenge, as changes in floating-point precision, boundary handling, array indexing, and operation order can affect numerical behavior and, consequently, scientific results [1, 2]. Large language models (LLMs) offer opportunities to accelerate the translation and modernization of legacy scientific software [3\textendash{}6]. However, successful code execution alone does not establish that a translated routine preserves the numerical behavior required by a modeling application.  Evaluating such implementations requires independent evidence of numerical agreement with reference implementations, quantitative performance measurements under specified computational conditions, and an explicit characterization of the scope and limitations of these assessments. Such evidence provides a basis for determining whether translated software is suitable for further integration and model-level scientific evaluation.

The modernization of Earth system models is not solely a programming-language translation problem. These models encode decades of scientific knowledge through numerical discretizations, physical parameterizations, computational assumptions, and dependencies that are often distributed across extensive software repositories. Preserving this knowledge while adapting implementations to emerging computational architectures requires a modernization strategy that integrates software engineering, numerical analysis, and domain-specific verification. Agentic systems offer an opportunity to support this process by decomposing modernization tasks into specialized responsibilities while maintaining explicit mechanisms for scientific oversight and computational evaluation.

This paper presents the first part of a multi-part study of agent-assisted scientific software modernization and reports three initial results from ATOM-Translate, an agentic framework developed within NASA\textquoteright{}s Agentic Translation and Orchestration of Models (ATOM) project. ATOM is part of the Earth Modeling Nexus, an integrated community of Earth system modeling efforts, and aims to establish an evidence-driven basis for decisions regarding larger model refactoring efforts. ATOM-Translate builds on State Machine Structured Agents [7] for orchestration and NVIDIA Object-Oriented Agents (NOOA) [8] for access to language models, separating agent-generated translation proposals from acceptance decisions made by an independent evaluator. This initial study focuses on five translation tasks involving routines from the Finite-Volume Cubed-Sphere Dynamical Core (FV3) [9] of the Goddard Earth Observing System (GEOS) model [10], translating Fortran implementations to JAX [27], a Python library for array computation and automatic differentiation. Subsequent studies will examine broader task families, integrated-model behavior, and the transfer of reviewed guidance across modeling applications to assess the applicability of the framework to larger refactoring efforts within the Nexus.

The selection of JAX as a translation target is motivated by its support for composable array transformations, just-in-time compilation, automatic differentiation, and execution across heterogeneous computational architectures. These capabilities provide opportunities to investigate accelerator portability and differentiable Earth system modeling within a common computational framework. Translating established numerical formulations into JAX may also facilitate the integration of physics-based model components with data-driven approaches, including machine learning parameterizations and hybrid modeling strategies. Realizing these opportunities, however, requires establishing numerical agreement with existing implementations before evaluating their behavior within larger modeling systems.

The primary motivation of this study is to establish a transparent and auditable basis for evaluating agent-generated translations of scientific software. A candidate implementation may fail due to numerical disagreement, execution errors, or failures in the orchestration workflow, each requiring distinct diagnostic and corrective strategies. Conversely, an implementation that satisfies numerical acceptance criteria may not achieve the desired computational performance. An effective modernization framework must therefore distinguish among these outcomes, evaluate numerical agreement and computational performance independently, and maintain traceability between evaluation decisions, candidate implementations, and their supporting evidence. This study addresses these requirements at the routine level, where controlled experiments against reference implementations enable systematic characterization of translation outcomes, numerical behavior, and computational performance.

We organize the study around three objectives. First, we assess whether feedback from executed numerical tests enables repair and whether specialist review adds value beyond a single agent or general self-review. Second, we evaluate numerical agreement with compiled Fortran separately from performance, including whether measured profiles can guide an accepted implementation toward a speed improvement. Third, we examine how a completed translation can yield a reviewable lesson and whether specific setup guidance reduces effort on another task. These objectives enable us to examine the expectations that external test results can support repair, that acceptance alone is insufficient evidence of speed, and that useful guidance must be evaluated on a subsequent task. The experiments are exploratory; they do not constitute a preregistered statistical test of these expectations.

The methodological contribution of this work is the integration of four complementary capabilities within a common scientific software modernization framework: (1) modular agent responsibilities that can be composed according to task requirements; (2) independent numerical evaluation that governs acceptance and provides executable feedback for refinement; (3) performance-guided optimization that separates computational efficiency from numerical correctness; and (4) an evidence-curation mechanism designed to convert completed experiments into reviewable guidance for subsequent tasks. Together, these capabilities establish an architecture for investigating not only whether scientific software can be translated using language models, but also how translation outcomes can be verified, improved, and systematically reused while retaining provenance to support wider adoption and increased scientific fidelity.

The results show successful repair after numerical feedback, no observed acceptance advantage from specialist review in the matched trials, and a performance improvement restricted to the larger tested CPU-tiles. The lesson experiments distinguish a staged precision recommendation from a separate setup intervention that reduced execution effort. These findings establish a bounded starting point for the larger study and identify the comparisons still needed before deploying translated routines or reusable guidance more broadly.

\section*{2. Related work}\mainsectionlabel{related}{2}

Prior work establishes that LLMs can assist scientific software translation through iteration and testing. Ranasinghe et al. study Fortran-to-C++ translation across platforms [3]. Fortran2CPP uses a Questioner\textendash{}Solver dialogue encompassing compilation, execution, testing, and correction to construct training data for translation [4]. Gupta et al. combine specialized agents and testing for Fortran-to-Kokkos translation [5]. Lahlou et al. study translation of a land-surface model to JAX using a reference implementation [6], while Koldunov et al. report an expert-directed port of the FESOM2 ocean model [12]. Complementing these translation studies, legoESM [28] develops a modular, differentiable Earth system model directly in JAX. These studies motivate reference-based translation and refinement; they do not make agent-generated software self-validating.

Research on self-correction distinguishes model-generated critique from correction informed by external evidence [21, 22]. This distinction motivates the numerical-feedback and review comparison here. Work on experiential learning, including ExpeL [19] and workspace optimization [20], motivates reusing task experience without updating model weights. Our narrower concern is how to qualify guidance before reuse in scientific software: a saved recommendation requires both evidence of its origin and a separate test of its benefit. The present results establish a process for that evaluation, not a general learning advantage.

The present study complements these efforts by investigating how agentic translation workflows can be structured around the verification requirements of scientific software. Rather than treating translation success as an isolated measure of functional correctness, ATOM-Translate integrates numerical acceptance, computational performance, and evidence retention within a common architecture. Its experimental design examines the respective contributions of executed numerical feedback, general self-review, and specialized agent responsibilities under a shared evaluation policy. This distinction is particularly important for Earth system models, where a syntactically valid and executable implementation may still introduce numerical discrepancies, alter physical behavior, or fail to deliver computational improvements. The resulting framework provides a basis for evaluating modernization strategies through traceable experimental evidence rather than relying exclusively on generated code or agent-reported outcomes.

The distinguishing feature of ATOM-Translate is not the individual use of language models, specialized agents, numerical tests, or persistent guidance. Rather, it is their integration within a scientific modernization workflow that explicitly separates candidate generation, numerical acceptance, computational performance, and qualification of reusable knowledge. This separation enables the contribution of individual workflow mechanisms to be examined against independently defined scientific and computational requirements.

\section*{3. Methods}\mainsectionlabel{methods}{3}

\subsection*{3.1 Architecture and agent responsibilities}\mainsectionlabel{architecture}{3.1}

ATOM-Translate employs a state machine-based agentic architecture that separates the generation and refinement of candidate translations from their independent evaluation and acceptance (Figure 1). The orchestration layer builds on State Machine Structured Agents [7], which provides a structured approach to managing agent state, coordinating agent interactions, and constraining workflow execution through explicit transition logic. Within ATOM-Translate, the orchestrator manages the progression of translation tasks, specifies agent responsibilities, provides access to relevant source code and task requirements, and enforces predefined workflow constraints and resource limits. Language model agents generate, critique, and refine candidate implementations, while an independent evaluator executes the corresponding acceptance checks and determines whether the implementations satisfy predefined numerical and execution criteria. Agents cannot independently approve their implementations or modify the acceptance criteria. In the experiments presented here, orchestration decisions followed predefined transition logic, while candidate generation and critique relied on live language model inference. This configuration enables a controlled evaluation of alternative agentic translation workflows without introducing autonomous workflow planning as an additional experimental variable. NVIDIA Object-Oriented Agents (NOOA) [8] provides access to the underlying language model. All agent roles in the workflow comparison used the same language model and reasoning configuration. Roles are differentiated by their instructions, assigned responsibilities, and expected outputs rather than by distinct model architectures, training procedures, or independent scientific expertise.

A central design principle of ATOM-Translate is that agent specialization should be determined by the requirements of the scientific task rather than imposed as a fixed workflow. A localized numerical transformation may require only implementation generation and executable feedback, whereas transformations involving complex dependencies, numerical stability, or accelerator-specific execution may benefit from additional architectural, validation, adversarial, or performance assessments. This modular organization enables the framework to accommodate different levels of task complexity while providing an experimental basis for determining when additional agent responsibilities justify their computational cost.

\begin{figure*}[t]
\centering
\includegraphics[width=\textwidth]{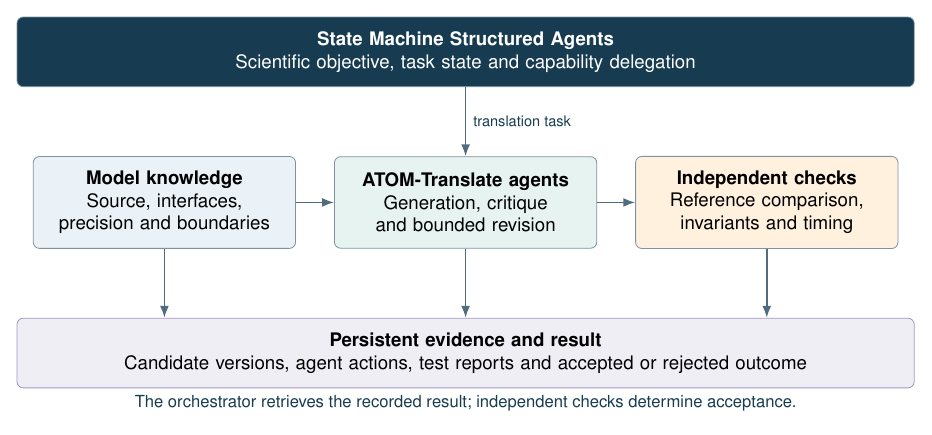}
\caption{Separation of scientific coordination, model knowledge, agent proposals, and independent acceptance in ATOM-Translate. The evaluated pathway uses scripted delegation through the state-machine runner and live inference for translation and critique. All three lower components contribute to the persistent evidence record.}
\end{figure*}

Figure 2 illustrates the functional decomposition of ATOM-Translate into seven base agent roles, each responsible for a distinct aspect of scientific software translation. This decomposition separates implementation generation, architectural analysis, numerical validation, adversarial assessment, and computational performance optimization into specialized responsibilities. The orchestration layer coordinates the selection and execution of these roles, facilitating the exchange of candidate implementations, diagnostic information, evaluation results, and recommendations throughout the translation process. RepositoryAgent generates and revises candidate implementations, while ArchitectureAgent analyzes software interfaces and dependencies. ValidationAgent examines whether the acceptance criteria adequately address the stated scientific objectives, whereas AdversarialAgent identifies potential failure modes through which an incorrect implementation could satisfy those criteria. PerformanceAgent analyzes measured computational performance and identifies potential bottlenecks, while AccelerationAgent proposes implementation revisions to improve performance. GEOSAgent serves as the architectural coordinator, overseeing the organization of these specialized responsibilities. Together, these roles constitute a modular catalog of capabilities that can be selectively composed into translation workflows rather than a mandatory sequence of seven agents. An optional eighth role, EvidenceCuratorAgent, operates after translation completion to identify and propose reusable lessons from recorded execution and evaluation evidence.

In the experiments presented in this study, the coordination responsibilities associated with GEOSAgent were implemented through predefined orchestration logic, allowing different combinations of agent roles to be evaluated under controlled conditions. The workflow comparison employs RepositoryAgent for implementation generation and repair, with ValidationAgent and AdversarialAgent introduced in the specialist configuration. The profile-guided translation experiment additionally incorporates PerformanceAgent and AccelerationAgent to support performance analysis and optimization, followed by EvidenceCuratorAgent after translation completion. ArchitectureAgent participates in the supplemental repair experiments. Across all configurations, acceptance decisions remain the responsibility of the independent evaluator; no agent role is authorized to approve candidate implementations or modify the predefined acceptance policy.

The separation of model inference, workflow coordination, domain knowledge, and numerical evaluation also supports architectural portability. Agent responsibilities are defined through task-specific instructions and structured interfaces rather than through dependencies on a particular language model or inference provider. Model-specific knowledge and acceptance policies can therefore be introduced independently of the shared translation infrastructure. This design is intended to support adaptation to additional scientific software repositories, computational backends, and Earth system model components without requiring a redesign of the underlying verification methodology.

\subsection*{3.2 Numerical evaluation and evidence records}\mainsectionlabel{evaluation}{3.2}

The numerical evaluator executes each candidate and compares its output elementwise with compiled Fortran from a fixed source revision. Absolute and relative tolerances are fixed before generation and cannot be relaxed by an agent. Independently specified physical checks, such as mass conservation and flat-state preservation where defined for a task, complement reference comparisons. Development tests provide feedback for revision: pass/fail status and the identifiers of at most 20 failed test cases. These identifiers are labels for predefined test cases, allowing the agent to identify which checks failed; the feedback does not include reference output arrays. We refer to this information as test feedback. It is produced by executing the implementation, rather than by asking another model to judge its plausibility. A candidate that passes development receives one held-out evaluation, which determines its final outcome. Held-out results are not returned for revision, and a held-out failure is terminal. The splits use distinct seeds, input dimensions, and numerical fingerprints.

A persistent record links each decision to the exact candidate bytes, reference executions, feedback available to the agents, and result returned to the orchestrator. Execution completion and numerical acceptance are stored as separate states. Interrupted and failed calls remain in the record rather than being silently retried. The handoff audit follows one piecewise parabolic method (PPM) [16] translation and an offline control without model inference to check whether the orchestrator reads those recorded states (Supplement Sections S2.2 and S2.3). These audits assess the handling of evidence, not autonomous scientific judgment.

\begin{figure*}[t]
\centering
\includegraphics[width=\textwidth]{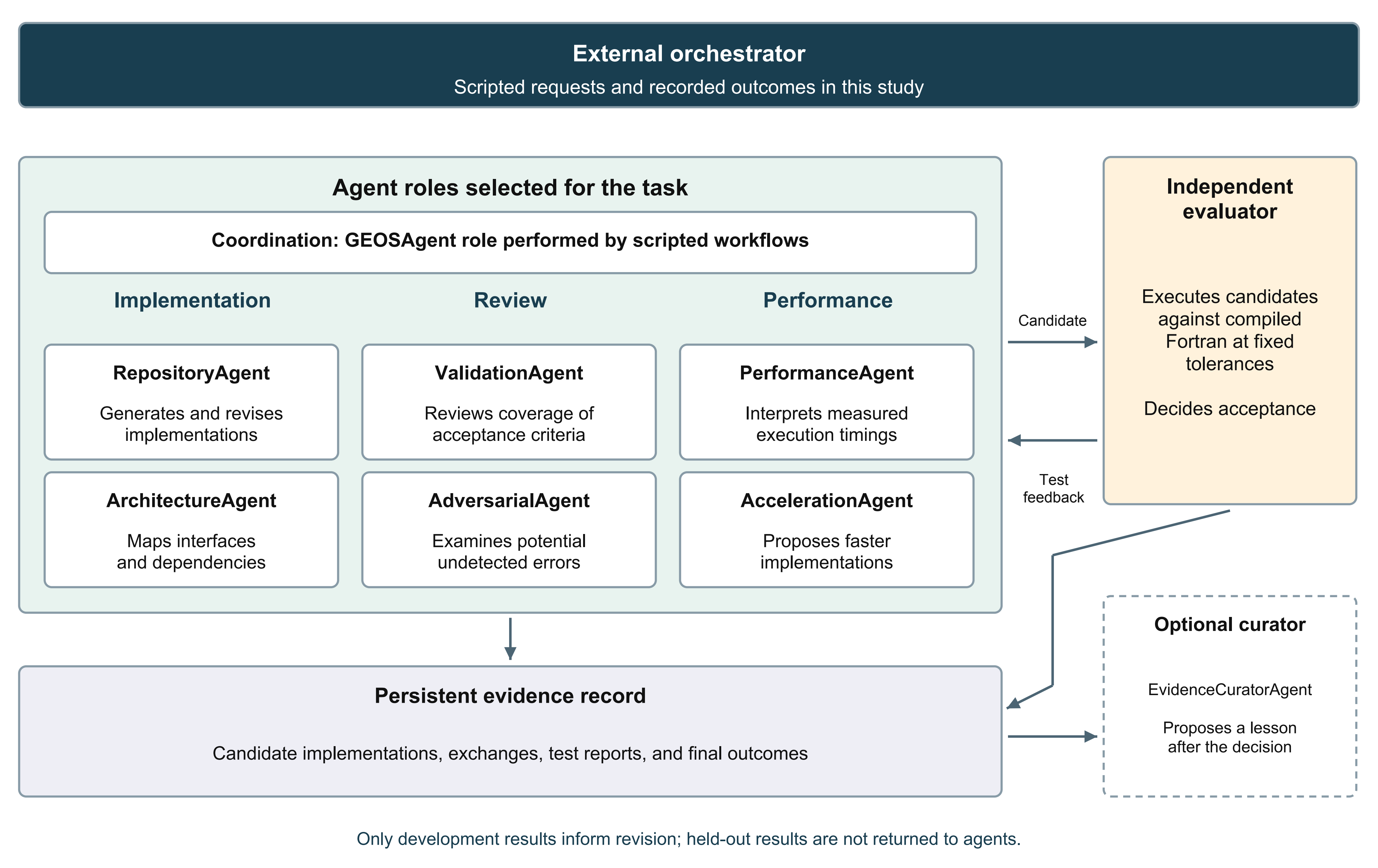}
\caption{Responsibilities and evidence flow in ATOM-Translate. A role is an instruction-defined responsibility assigned to the common language model. The three specialist groups support implementation, review, and performance analysis; a task selects only the roles it requires. Scripted coordination supplies requests, and the independent evaluator executes candidates and decides acceptance. Development results can inform revision; held-out results cannot. The optional curator reads the completed record after the translation decision and proposes guidance for review. The diagram shows the available architecture, not a claim that all roles participate in every experiment.}
\end{figure*}

\subsection*{3.3 Workflow comparison}\mainsectionlabel{workflow-methods}{3.3}

The workflow comparison evaluates whether numerical test feedback and specialist review change translation acceptance. The five tasks come from related routines in the GEOS-ESM FV3 repository, with 1,368 (PPM, combining xppm and yppm), 14 (fillz), 16 (pert\_ppm), 20 (fill\_gfs), and 128 (fv\_tp\_2d) checks in each development and held-out split, covering float32 and float64. Four workflows were compared: one-shot generation; single-agent generation with numerical repair and at most two candidates; generation, two general self-reviews, and revision; and generation, ValidationAgent and AdversarialAgent reviews, and revision, the specialist team. The self-review and specialist workflows share a four-call round structure and differ in reviewer instructions, and every workflow received the same model, source, interface, precision context, and acceptance policy. PPM and fillz ran twice per workflow and the three other tasks once, giving 28 trials in seven task and repetition blocks; trial limits and cohort design are in Supplement Sections S3.4 and S3.5.

The outcome measures are held-out acceptance, numerical rejection, runtime error, supervision timeout, and model-call cost. A runtime error prevents comparable output; a supervision timeout means that source inspection preceding execution exceeded its deadline. The principal cohort used a 120-second source-inspection deadline; the extension used 600 seconds and was selected after observing the principal comparison. Accordingly, pooled counts are descriptive. Audits replayed retained candidates without new model calls to distinguish numerical failures from delayed inspection and to assess whether review changed acceptance.

\subsection*{3.4 Numerical agreement and performance protocols}\mainsectionlabel{performance-methods}{3.4}

The PPM cases evaluate xppm and yppm against compiled Fortran using 1,368 checks in each development and held-out split. Both absolute and relative tolerances are 2 \ensuremath{\times} 10\textsuperscript{-}\textsuperscript{1}\textsuperscript{2} for double precision (float64) and 3 \ensuremath{\times} 10\textsuperscript{-}\textsuperscript{6} for single precision (float32), fixed before generation. Each split spans 19 order settings, two axes, three qualified boundary configurations, two precisions, and six field families. The axes are correlated variants, not independent algorithm replications. The reference is compiled with bounds checking and without fast-math transformations.

Two cases examine performance separately from numerical acceptance. The initial acceleration case compares a baseline and revised JAX implementation over eight small PPM configurations in six independent, order-balanced CPU runs. Its ratio is baseline time divided by revised time. The later profile-guided case uses measured timings to inform PerformanceAgent and AccelerationAgent. It compares compiled Fortran with JAX in four order-balanced paired CPU blocks, covering float32 and float64 in both coordinate directions. The 512 \ensuremath{\times} 128 tiles are the primary conditions; 256 \ensuremath{\times} 64 tiles are diagnostic. The registered primary criterion requires the minimum Fortran-to-JAX time ratio across every primary condition and block to exceed 1.01. Timings measure steady component execution with resident inputs and exclude compilation, data movement, and full-model coupling. The follow-up was designed after an earlier failure and is reported as an outcome-informed case.

\subsection*{3.5 Lesson review and setup-guidance experiment}\mainsectionlabel{lesson-methods}{3.5}

A lesson is a scoped recommendation derived from a completed task for possible use in a later task. EvidenceCuratorAgent reads selected completed evidence and drafts a lesson for a named role. It must cite the immutable, hash-verified run record, identify the conditions in which the recommendation applies, and state what the evidence does not establish. Human review approves or rejects its scope, but approval alone does not activate guidance. Qualification requires paired baseline and guided replays on at least two distinct source tasks outside the lesson\textquoteright{}s origin, with matched model and evaluation policy, no acceptance regression, at least one improvement, and a bound on additional model calls. Only a qualified, versioned lesson can be loaded as advisory guidance. The software implements these checks and verifies replay records and hashes; it does not establish the scientific independence or representativeness of the selected tasks. This process changes supplied instructions, not model weights or scientific acceptance criteria.

A separate experiment tests the narrower effect of setup guidance on execution effort. An attempted steepz execution exposed an environment problem: one of two available Python interpreters could not import JAX. An agent identified the problem and generated a lesson describing the correction. That guidance was supplied during execution of a different routine, copy\_corners, with the previously accepted JAX implementation held fixed. Three conditions compare no guidance, a neutral reminder, and the specific setup lesson. Each includes three counted runs; a preliminary set of three runs is excluded. Numerical acceptance uses 24 held-out comparisons with compiled Fortran, and effort is measured by model calls and reported tokens.

\section*{4. Results}\mainsectionlabel{results}{4}

\subsection*{4.1 Test feedback and translation acceptance}\mainsectionlabel{workflow-results}{4.1}

The PPM handoff and offline control showed that the orchestrator read the component\textquoteright{}s recorded execution and validation states, rather than an agent\textquoteright{}s claim of success (Supplement Sections S2.2 and S2.3). The workflow comparison below evaluates translation outcomes within that scripted process.

Numerical repair, self-review, and the specialist team each accepted seven of seven translations (Table 1). One-shot generation accepted three of seven; its other four outcomes were one held-out numerical rejection, one array-shape error inside generated code, and two supervision timeouts. These are different kinds of failure (Table 1). Only the held-out rejection was a measured numerical disagreement with Fortran; the runtime error and timeouts prevented numerical evaluation within their trials. Single-agent numerical repair reached its seven acceptances with 9 inference calls, against 28 for self-review and 32 for the specialist team. The specialist team matched self-review in all seven matched blocks: seven ties, no specialist wins, no specialist losses. Across all workflows the comparison used 76 calls and 2,128,983 reported tokens.

From a computational resource perspective, single-agent numerical repair achieved the same observed acceptance as general self-review and specialist review while requiring 67.9\% and 71.9\% fewer inference calls, respectively. These results motivate the use of executable numerical feedback as a primary refinement mechanism and suggest that additional agent responsibilities should be introduced selectively, according to the characteristics of the translation task and the evidence required for its evaluation.

\begin{table*}[t]
\centering
\caption{Translation acceptance across seven task and repetition blocks. Each trial ends in exactly one of the four outcomes shown; agent calls are totals over the seven trials.}
\small\setlength{\tabcolsep}{5pt}\renewcommand{\arraystretch}{1.18}
\begin{tabular}{@{}p{0.22\textwidth}p{0.10\textwidth}p{0.16\textwidth}p{0.13\textwidth}p{0.17\textwidth}p{0.10\textwidth}@{}}
\toprule
\textbf{Workflow} & \textbf{Accepted} & \textbf{Held-out rejection} & \textbf{Runtime error} & \textbf{Supervision timeout} & \textbf{Agent calls} \\
\midrule
One shot & 3/7 & 1 & 1 & 2 & 7 \\
Numerical repair & 7/7 & 0 & 0 & 0 & 9 \\
Self-review & 7/7 & 0 & 0 & 0 & 28 \\
Specialist team & 7/7 & 0 & 0 & 0 & 32 \\
\bottomrule
\end{tabular}
\end{table*}

Test feedback supported repair within individual trials. In the second single-agent repair trial on PPM, development failures fell from 96 of 1,368 to zero. In the second specialist-team trial on PPM, they fell from 160 to zero. In single-agent repair on coupled transport, they fell from two of 128 to zero. Each revised candidate then passed its held-out split. A failed development case means that an output element exceeded the fixed numerical tolerance or that a task-specific physical check failed; it does not mean that the agent itself malfunctioned. The one-shot PPM rejection illustrates why a separate held-out split is needed: that candidate passed development but failed 28 held-out cases.

Two audits of the retained record bear on this result, and neither used new model calls. The unchanged candidates from the two supervision-timeout trials were evaluated after delayed inspection and both passed, although their registered outcomes remain timeouts. Two of the four one-shot failures therefore arose at the supervision gate, not from numerical incorrectness. In the six reviewed extension trials, the exact first proposal and first revision were replayed on both splits; all six first proposals and all six first revisions passed. Review changed source but rescued no acceptance, so a successful reviewed translation is not evidence that review caused the success.

These results show that numerical test feedback can support repair, while the additional reviewer roles did not improve acceptance in the seven matched blocks. The within-trial reductions in failed checks provide more direct evidence of repair than the overall difference from one-shot generation, because two one-shot failures occurred before numerical evaluation. The matched specialist and self-review outcomes neither establish a specialist advantage nor demonstrate equivalence between workflows. All roles used the same model, and the orchestrator was common to every workflow, so neither independent expertise nor the orchestrator\textquoteright{}s causal contribution was isolated.

Additional repair experiments examined the ability of role-conditioned agents to identify and correct deliberately introduced numerical defects in an accepted coupled-transport implementation (Supplement Section S6). Across three eight-trial studies, the experiments exposed limitations in agent-visible tool contracts, demonstrated the construction of executable numerical counterexamples, and evaluated repair under interacting implementation defects. In the final study, both general sequential repair and the specialist team corrected all four mutated implementations. These results highlight the importance of interpretable execution evidence and well-defined tool interfaces in agentic scientific workflows, while further motivating the selective deployment of specialized agent responsibilities.

\subsection*{4.2 Numerical agreement and measured performance}\mainsectionlabel{performance-results}{4.2}

The final profile-guided xppm and yppm candidate passed all 1,368 development and all 1,368 held-out comparisons at the tolerances specified in Section 3.4. This establishes numerical agreement over the tested domain, not proof of program equivalence or model-level scientific fidelity. Reference comparison can also preserve a defect already present in the source. A controlled audit illustrates the complementary role of reference and physical checks: rewriting two expressions in an accepted transport candidate into an algebraically equivalent factored form caused two development and six held-out numerical failures while every physical-invariant check still passed (Supplement Section S5.3).

This observation illustrates a fundamental distinction between conventional software translation and the modernization of numerical scientific software. Transformations that are algebraically equivalent in exact arithmetic may produce different computational behavior under finite-precision arithmetic, particularly when intermediate operations, rounding, and cancellation affect subsequent numerical calculations. Furthermore, preservation of global physical invariants does not necessarily guarantee agreement in local numerical behavior. The combined use of reference-based comparisons and independently specified physical checks therefore provides complementary evidence for evaluating translated scientific implementations.

The profile-guided translation proceeded through an initial numerical failure (Figure 3). The first attempt failed hundreds of double-precision development comparisons because literal coefficients had been rounded through single precision. The scripted orchestrator then issued a new request that stated the Fortran compiler-precision rule. The resulting candidate passed the development suite but was slow: on the larger 512 \ensuremath{\times} 128 tiles its worst ratio of Fortran time to JAX time was 0.334. PerformanceAgent interpreted the measured profile, and AccelerationAgent proposed a distinct implementation. That revision is the candidate that passed both splits.

\begin{figure*}[t]
\centering
\includegraphics[width=\textwidth]{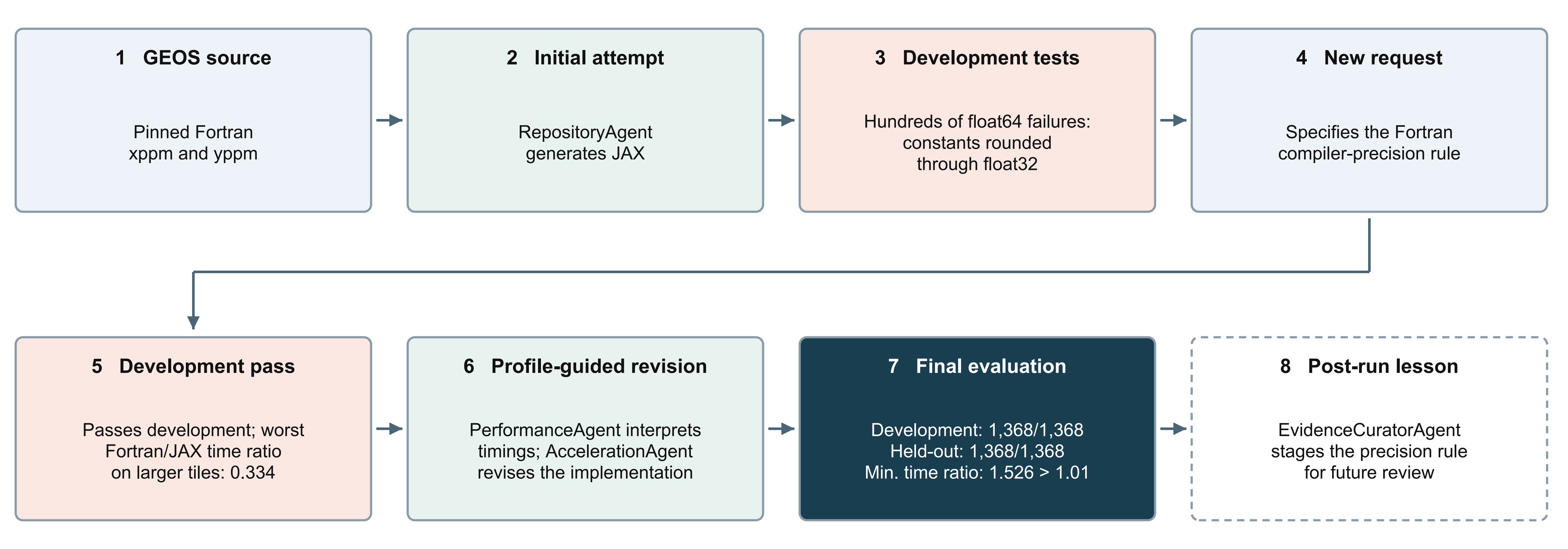}
\caption{Lineage of the profile-guided xppm/yppm translation, from pinned Fortran source to the accepted JAX candidate. Each box is a recorded step, and the independent evaluator, not an agent, decided every pass and failure. RepositoryAgent generated and revised the candidate, and ValidationAgent and AdversarialAgent also reviewed it. The final, dashed box is a post-run proposal whose benefit is untested. The precision rule stated by the second request (step 4) is the lesson the curator later staged (step 8; Section 4.3). Figure 4 shows the timings.}
\end{figure*}

The earlier acceleration case illustrates why numerical acceptance and speed must be reported separately. The revised JAX implementation passed the held-out checks, but baseline-to-revised timing ratios ranged from 0.95 to 1.12, with a median of 1.03. This range crosses parity, and both implementations remained slower than compiled Fortran on those small tiles. In the subsequent profile-guided case, the minimum ratio of Fortran time to JAX time across all primary conditions and timing blocks was 1.53, exceeding the registered threshold of 1.01. Figure 4 displays the median ratios for each condition; the acceptance decision used the minimum across conditions and blocks, rather than those medians.

Performance depended on tile size. On the smaller 256 \ensuremath{\times} 64 diagnostic tiles, Fortran-to-JAX time ratios ranged from 0.33 to 0.68, so the revised JAX implementation remained slower than Fortran. On the tested 512 \ensuremath{\times} 128 primary tiles, every measured condition exceeded the registered speed criterion. These measurements support a CPU component-level improvement under the stated conditions. They do not establish a graphics processing unit (GPU) or whole-model speedup. Because the follow-up was designed after the earlier failure, it demonstrates a possible route from performance measurements to a faster accepted implementation, rather than providing an independent replication of a predetermined optimization procedure.

The progression from an initially accepted but computationally inefficient implementation to a numerically verified implementation that outperformed the compiled reference on larger tiles illustrates the importance of incorporating measured performance into agentic refinement. Rather than treating acceleration as an intrinsic consequence of translation to a modern computational framework, ATOM-Translate treats it as a separate optimization objective governed by empirical measurements. This distinction is particularly relevant to Earth system models, where computational performance depends on problem dimensions, memory access patterns, numerical precision, and the characteristics of the target execution architecture.

\begin{figure*}[t]
\centering
\includegraphics[width=\textwidth]{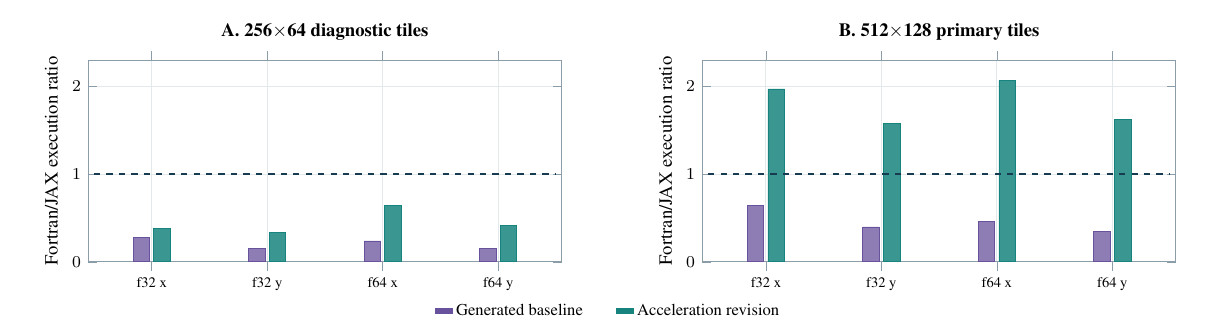}
\caption{Measured source-to-JAX GEOS PPM component performance in the outcome-informed follow-up. Bars are medians of four order-balanced paired CPU blocks; the dashed line is Fortran parity. The registered decision uses the minimum ratio of every primary case in every block, not the displayed medians: 1.53 versus a required 1.01. The smaller diagnostic tiles remain below parity. No GPU or full-model speedup follows from these data.}
\end{figure*}

\subsection*{4.3 Lessons learned and initial guidance results}\mainsectionlabel{lesson-results}{4.3}

The implemented review process produced a staged lesson after the final evaluation of the profile-guided case. The curator examined the completed numerical and performance records and proposed that Fortran REAL constants be interpreted at the active compiler precision, avoiding an unintended single-precision intermediate when constructing double-precision JAX constants. It also recommended comparisons with independently compiled references in both precisions. The precision rule was supplied in a new translation request after the first attempt failed; it was not discovered by the curator. Its later extraction demonstrates that the completed record can support a scoped, reviewable recommendation. It does not establish that curation caused numerical acceptance or the speedup. The lesson had not undergone human approval or the required paired-replay qualification (Figure 5), and its benefit in later translations remains untested.

In the separate setup-guidance experiment, all three counted runs in each arm passed all 24 held-out checks against compiled Fortran. Unguided and neutral-reminder runs selected the interpreter without JAX first and recovered on a second call; guided runs selected the working interpreter immediately. Guided execution therefore required three calls across three runs, compared with six calls in each other arm, and used 52\% fewer reported tokens. The unchanged acceptance outcomes and ineffective neutral reminder are consistent with a benefit from the specific setup information in this small experiment. Because the JAX implementation was held fixed, this result concerns execution effort, not improved code generation. The lesson was supplied directly rather than qualified through the full curator pathway, so this experiment does not establish the effectiveness of that pathway or cumulative learning across translations.

Beyond the immediate reduction in execution effort, these experiments motivate a broader approach to retaining operational and scientific knowledge throughout the modernization process. Translation failures, numerical counterexamples, precision requirements, and unsuccessful optimization strategies represent potentially valuable information that would otherwise remain isolated within individual experiments. The evidence-curation pathway provides a mechanism for capturing such information as scoped and traceable recommendations, establishing the infrastructure necessary to investigate cumulative improvements in subsequent translation workflows.

\begin{figure*}[t]
\centering
\includegraphics[width=\textwidth]{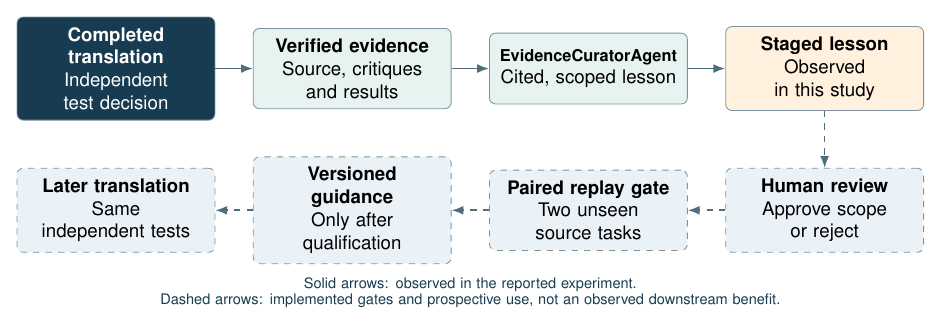}
\caption{The optional EvidenceCuratorAgent makes a completed translation a possible source of reusable knowledge. This study observed the upper sequence, ending in a staged precision lesson. Human approval and qualified paired replay precede later use; neither was performed for the reported lesson.}
\end{figure*}

\section*{5. Discussion and limitations}\mainsectionlabel{discussion}{5}

The results of this study motivate an approach to scientific
software modernization in which agentic capabilities are
organized around measurable scientific and computational
objectives rather than code generation alone. Executed
numerical feedback, independent verification, performance
measurements, and evidence retention provide complementary
mechanisms for evaluating and refining translated scientific
software.

\subsection*{5.1 Implications for agentic scientific software modernization}\mainsectionlabel{discussion-implications}{5.1}

The effectiveness of agentic scientific software modernization
depends not only on the capabilities of the underlying language
model but also on the quality of the evidence available during
refinement. Consistent with previous research on language
model self-correction [21, 22], executed numerical feedback
establishes a direct connection between proposed
implementations and their computational behavior, enabling
agents to revise candidates in response to measurable
discrepancies rather than relying exclusively on model-generated
assessments.

The observed efficiency of single-agent numerical repair
motivates a task-adaptive approach to agent allocation, in
which specialist responsibilities are introduced according to
the characteristics of the scientific problem, its software
dependencies, and its verification requirements. This
perspective aligns with broader research examining the
conditions under which agent specialization, model
heterogeneity, and system scaling provide measurable
benefits [14, 15]. Although specialist review did not improve
acceptance in the matched trials, its potential value extends
beyond translation acceptance to architectural analysis,
identification of validation gaps, and construction of
numerical counterexamples.

The supplementary repair experiments further highlight the
importance of agent-tool interfaces. Discrepancies between
agent-visible contracts and execution constraints contributed
to unsuccessful trials, while subsequent experiments with
revised interfaces achieved higher observed acceptance.
Distinguishing infrastructure and execution failures from
translation errors is particularly important when evaluating
agent-generated software [24]. These findings suggest that
agentic scientific workflows should place comparable emphasis
on model capabilities, evidence quality, tool interfaces,
and workflow design rather than agent count alone.

The observed results challenge the assumption that increasing agent specialization necessarily improves scientific translation outcomes. Across the evaluated tasks, executable numerical feedback provided a more inference-efficient refinement mechanism than mandatory specialist review. This finding motivates architectures that support selective escalation of agent responsibilities rather than requiring additional review stages for every translation.

\subsection{5.2 Numerical verification and computational performance}

Scientific software modernization requires verification
strategies that account for floating-point precision,
operation ordering, boundary conditions, and the propagation
of numerical errors through coupled calculations [1, 23].
The controlled arithmetic audit demonstrates that algebraically
equivalent transformations can produce numerical
discrepancies despite satisfying prescribed physical
invariants. Reference-based comparisons and independently
defined physical checks therefore provide complementary
forms of evidence, neither of which alone establishes
model-level scientific fidelity.

These observations motivate a hierarchical verification
strategy that progresses from routine-level numerical
comparisons and physical invariants to coupled-component
evaluation, integrated-model benchmarks, and ensemble-based
scientific assessments [2, 25]. Within this hierarchy,
ATOM-Translate provides a mechanism for establishing
traceable numerical evidence before candidate implementations
advance to more computationally expensive stages of
evaluation.

The performance experiments similarly demonstrate that
numerical acceptance and computational efficiency must be
evaluated independently, consistent with broader efforts
to evaluate language-model-generated computational kernels
[11]. The progression from an initially inefficient
implementation to a faster, numerically accepted
implementation on larger tiles illustrates the value of
incorporating measured performance into agentic refinement.
The continued performance disadvantage on smaller tiles
emphasizes the workload dependence of these improvements.

This methodology provides a foundation for investigating
vectorization, memory-layout transformations, compiler-aware
optimization, and accelerator-oriented execution strategies.
The capabilities of JAX [27], together with emerging efforts
in differentiable Earth system modeling [6, 28], additionally
motivate investigations into differentiable numerical
components and hybrid physics-based and data-driven modeling
approaches. These opportunities introduce further requirements
for gradient verification, numerical stability, and
coupled-model evaluation.

\subsection{5.3 Evidence curation and cumulative knowledge}

Large-scale scientific software modernization involves
related numerical routines, recurring implementation patterns,
shared dependencies, and common computational constraints.
Treating each translation as an isolated task limits
opportunities to exploit knowledge acquired during previous
modernization efforts. Previous research on experiential
learning and workspace optimization has explored mechanisms
for retaining and reusing agent-generated knowledge without
modifying model weights [19, 20].

The evidence-curation architecture addresses this challenge
by distinguishing the retention of experimental experience
from its qualification for future use. Numerical
counterexamples, precision requirements, execution failures,
and unsuccessful optimization strategies can be retained as
scoped recommendations associated with their supporting
evidence and applicability conditions. This approach builds
on principles of scientific workflow reproducibility and
agentic provenance [17, 18], while introducing explicit
qualification requirements before guidance can influence
subsequent translation tasks.

The staged precision lesson demonstrates the extraction of
such a recommendation from a completed translation, while
the separate setup-guidance experiment provides initial
evidence that specific guidance can reduce execution effort
on another routine. Together, these experiments motivate
further investigation into whether qualified guidance can
reduce recurring numerical errors, improve translation
efficiency, and support knowledge transfer across scientific
software components. This initial results show this improvement 
both in run execution and token usage.

Future evaluations should also consider negative transfer,
where guidance derived from one task introduces inappropriate
assumptions into another. Human review, explicit applicability
conditions, and independent evaluation provide mechanisms
for managing this risk without modifying model weights or
relaxing scientific acceptance criteria.

\subsection{5.4 Applicability across Earth system models}

Although the present experiments focus on the GEOS FV3
dynamical core, the architectural principles of ATOM-Translate
are currently being extended beyond a single modeling system.
Recent modernization efforts involving atmospheric, oceanic,
and land surface modeling components illustrate the broader
interest in adapting established numerical formulations to
modern computational frameworks [1, 6, 12].

Within NASA's Earth Modeling Nexus, the separation of shared
agentic capabilities from model-specific knowledge and
evaluation policies provides a potential foundation for
adapting the framework to atmospheric, oceanic, land surface,
and cryospheric modeling applications. Such adaptation
requires domain-specific source context, reference
implementations, scientific acceptance criteria, and
integration protocols, while retaining common mechanisms
for translation, verification, performance assessment,
and knowledge curation.

The modular architecture also supports the investigation of
alternative language models, orchestration frameworks, and
computational backends. Most importantly, persistent experimental records
can facilitate collaboration across modeling teams by
preserving the relationship between proposed software
transformations, their scientific requirements, and the
evidence supporting their acceptance.

\subsection{5.5 Limitations and threats to validity}

The experiments were designed around a small set of related
GEOS FV3 routines, allowing detailed examination of translation
outcomes but limiting conclusions about larger software systems.
The number of repetitions, differences in source-inspection
deadlines, and use of a common language model constrain the
interpretation of the workflow comparison. Agents generated candidates, 
critiques, revisions, and lesson proposals through live model inference within predefined workflows. Role selection, delegation order, and stopping rules were fixed by the experimental protocol. These experiments therefore evaluate
agentic translation within controlled workflows; they do not
evaluate autonomous planning by the orchestration layer or isolate
that layer's contribution.

The numerical and performance results reflect the conditions
under which the experiments were conducted. Agreement with
compiled Fortran does not establish scientific equivalence
at the model level, and the measured acceleration is specific
to the tested workloads. These considerations
are particularly relevant when extending ATOM-Translate
from individual numerical routines to the modernization
of coupled Earth system models.

\section*{6. Conclusions and future work}\mainsectionlabel{conclusions}{6}

ATOM-Translate establishes an evidence-driven framework for agent-assisted scientific software modernization by integrating modular agent responsibilities, independent numerical verification, performance-guided refinement, and structured knowledge retention. Through a series of experiments involving the GEOS FV3 dynamical core, this study demonstrates how executed numerical feedback can support translation repair, how measured performance can guide computational optimization, and how completed experiments can provide the basis for reviewable guidance.

The results indicate that increasing the number of agent responsibilities does not necessarily improve translation acceptance, highlighting the importance of selecting workflows according to task requirements and available evidence. The successful translation and optimization of the piecewise parabolic method routines further demonstrate the feasibility of achieving numerical agreement with compiled Fortran while obtaining computational improvements under specified execution conditions. Together, these findings establish a methodological foundation for investigating larger-scale agent-assisted modernization of Earth system model software.

The next stages should expand the workflow comparison across additional model families and heterogeneous agent models, with fixed resource limits and more repetitions and broader software coverage. They should evaluate accepted translations in coupled simulations, examine sustained conservation and ensemble behavior, and measure accelerator and end-to-end performance where relevant. Finally, the staged precision lesson and additional recommendations should undergo human review and matched replay qualification before their benefit is claimed. A pathway that turns completed runs into reviewed guidance is built and has captured one lesson; testing its benefit is the next step. These are first results on related routines from one model family. For NASA's Nexus models, these results support further evaluation of agent-assisted refactoring, but broader claims of scientific fidelity and performance will require integrated-model testing and additional model families.

The long-term opportunity for agentic scientific software modernization extends beyond the automated translation of individual routines. It lies in establishing a systematic process through which scientific knowledge, numerical requirements, computational measurements, and lessons from previous experiments can inform the continued evolution of complex modeling systems. ATOM-Translate provides an initial foundation for investigating this capability within NASA's Earth Modeling Nexus, supporting a transition from isolated code-generation experiments toward evidence-driven modernization workflows.

\section*{Code and Data Availability}

The ATOM-Translate implementation, numerical evaluation
protocols, and associated experimental artifacts are maintained
in \url{https://github.com/NexusATOM/nexus-atom-translate}
and \url{https://github.com/NexusATOM/nexus-atom-geos}. Archived software snapshots are available as ATOM-Translate
version 0.1.0 [29] and
nexus-atom-geos version 0.2.0 [30].
The underlying orchestration software is maintained separately
and is not currently distributed with these releases.
The agent roles, workflow definitions, and validation protocols
are designed to be independent of the underlying LLM harness,
supporting adaptation to alternative orchestration frameworks
and model providers. Additional reproduction instructions
and experimental details are provided in the supplementary
material.

\section*{LLM assistance and attribution}

Claude Sonnet 5.5 [26] assisted with editorial revision of the full-length manuscript from which this paper was derived, and Claude Fable 5.1 with drafting this paper. The authors reviewed and verified the final text and take full responsibility for the accuracy, integrity, and content of the manuscript.

\section*{References}

\noindent\hangindent=1.6em\hangafter=1 [1] A. Dipankar et al., \textquotedblleft{}Toward exascale climate modelling: a python DSL approach to ICON\textquoteright{}s (icosahedral nonhydrostatic) dynamical core (icon-exclaim v0.2.0),\textquotedblright{} Geosci. Model Dev., vol. 19, pp. 713\textendash{}729, 2026, doi: 10.5194/gmd-19-713-2026.\par\smallskip

\noindent\hangindent=1.6em\hangafter=1 [2] M. E. Kelleher and S. Mahajan, \textquotedblleft{}Enhanced climate reproducibility testing with false discovery rate correction,\textquotedblright{} Earth Syst. Dynam., vol. 17, pp. 23\textendash{}39, 2026, doi: 10.5194/esd-17-23-2026.\par\smallskip

\noindent\hangindent=1.6em\hangafter=1 [3] N. R. Ranasinghe et al., \textquotedblleft{}LLM-Assisted Translation of Legacy FORTRAN Codes to C++: A Cross-Platform Study,\textquotedblright{} arXiv:2504.15424, 2025.\par\smallskip

\noindent\hangindent=1.6em\hangafter=1 [4] L. Chen et al., \textquotedblleft{}Fortran2CPP: Automating Fortran-to-C++ Translation using LLMs via Multi-Turn Dialogue and Dual-Agent Integration,\textquotedblright{} arXiv:2412.19770v2, 2025.\par\smallskip

\noindent\hangindent=1.6em\hangafter=1 [5] S. Gupta et al., \textquotedblleft{}From Legacy Fortran to Portable Kokkos: An Autonomous Agentic AI Workflow,\textquotedblright{} arXiv:2509.12443v3, 2025.\par\smallskip

\noindent\hangindent=1.6em\hangafter=1 [6] A. Lahlou, L. Hawkins, and P. Gentine, \textquotedblleft{}Systematic LLM Translation of Legacy Scientific Code to Differentiable Frameworks: Application to a Land Surface Model,\textquotedblright{} arXiv:2606.07681, 2026.\par\smallskip

\noindent\hangindent=1.6em\hangafter=1 [7] J. Millison et al., \textquotedblleft{}State Machine Structured Agents for Physical Science Reasoning,\textquotedblright{} Proceedings of the AAAI Symposium Series, vol. 8, no. 1, pp. 474\textendash{}483, 2026, doi: 10.1609/aaaiss.v8i1.42579.\par\smallskip

\noindent\hangindent=1.6em\hangafter=1 [8] P. Furgale et al., \textquotedblleft{}NVIDIA-labs OO Agents: Native Python Object-Oriented Agents,\textquotedblright{} arXiv:2607.20709, 2026.\par\smallskip

\noindent\hangindent=1.6em\hangafter=1 [9] L. Harris, X. Chen, W. Putman, L. Zhou, and J.-H. Chen, \textquotedblleft{}A Scientific Description of the GFDL Finite-Volume Cubed-Sphere Dynamical Core,\textquotedblright{} NOAA Tech. Memo. OAR GFDL 2021-001, 2021.\par\smallskip

\noindent\hangindent=1.6em\hangafter=1 [10] J. E. Nielsen et al., \textquotedblleft{}Chemical Mechanisms and Their Applications in the Goddard Earth Observing System (GEOS) Earth System Model,\textquotedblright{} J. Adv. Model. Earth Syst., vol. 9, 2017, doi: 10.1002/2017MS001011.\par\smallskip

\noindent\hangindent=1.6em\hangafter=1 [11] A. Ouyang et al., \textquotedblleft{}KernelBench: Can LLMs write efficient GPU kernels?\textquotedblright{} arXiv:2502.10517, 2025.\par\smallskip

\noindent\hangindent=1.6em\hangafter=1 [12] N. Koldunov et al., \textquotedblleft{}An Ocean Model Ported by a Large Language Model: Experience and Lessons from FESOM2 (Fortran to C to C++/Kokkos),\textquotedblright{} arXiv:2606.11356, 2026.\par\smallskip

\noindent\hangindent=1.6em\hangafter=1 [13] X. Wang et al., \textquotedblleft{}OpenHands: An open platform for AI software developers as generalist agents,\textquotedblright{} arXiv:2407.16741v3, 2025.\par\smallskip

\noindent\hangindent=1.6em\hangafter=1 [14] H. Zhang et al., \textquotedblleft{}Stop Overvaluing Multi-Agent Debate\textemdash{}We Must Rethink Evaluation and Embrace Model Heterogeneity,\textquotedblright{} arXiv:2502.08788v3, 2025.\par\smallskip

\noindent\hangindent=1.6em\hangafter=1 [15] Y. Kim et al., \textquotedblleft{}Towards a Science of Scaling Agent Systems,\textquotedblright{} arXiv:2512.08296v3, 2026.\par\smallskip

\noindent\hangindent=1.6em\hangafter=1 [16] P. Colella and P. R. Woodward, \textquotedblleft{}The piecewise parabolic method (PPM) for gas-dynamical simulations,\textquotedblright{} J. Comput. Phys., vol. 54, no. 1, pp. 174\textendash{}201, 1984, doi: 10.1016/0021-9991(84)90143-8.\par\smallskip

\noindent\hangindent=1.6em\hangafter=1 [17] S. P. Huber et al., \textquotedblleft{}AiiDA 1.0, a scalable computational infrastructure for automated reproducible workflows and data provenance,\textquotedblright{} Scientific Data, vol. 7, art. 300, 2020, doi: 10.1038/s41597-020-00638-4.\par\smallskip

\noindent\hangindent=1.6em\hangafter=1 [18] R. Souza et al., \textquotedblleft{}PROV-AGENT: Unified Provenance for Tracking AI Agent Interactions in Agentic Workflows,\textquotedblright{} in IEEE International Conference on e-Science, 2025. Preprint: arXiv:2508.02866v3.\par\smallskip

\noindent\hangindent=1.6em\hangafter=1 [19] A. Zhao, D. Huang, Q. Xu, M. Lin, Y.-J. Liu, and G. Huang, \textquotedblleft{}ExpeL: LLM Agents Are Experiential Learners,\textquotedblright{} Proc. AAAI Conf. Artif. Intell., vol. 38, no. 17, pp. 19632\textendash{}19642, 2024, doi: 10.1609/aaai.v38i17.29936.\par\smallskip

\noindent\hangindent=1.6em\hangafter=1 [20] E. Sarafian, G. Kaplun, R. Banner, D. Soudry, and B. Ginsburg, \textquotedblleft{}Workspace Optimization: How to Train Your Agent,\textquotedblright{} arXiv:2605.09650, 2026.\par\smallskip

\noindent\hangindent=1.6em\hangafter=1 [21] J. Huang et al., \textquotedblleft{}Large Language Models Cannot Self-Correct Reasoning Yet,\textquotedblright{} in Proc. Int. Conf. Learning Representations (ICLR), 2024, arXiv:2310.01798.\par\smallskip

\noindent\hangindent=1.6em\hangafter=1 [22] R. Kamoi, Y. Zhang, N. Zhang, J. Han, and R. Zhang, \textquotedblleft{}When Can LLMs Actually Correct Their Own Mistakes? A Critical Survey of Self-Correction of LLMs,\textquotedblright{} arXiv:2406.01297v3, 2024.\par\smallskip

\noindent\hangindent=1.6em\hangafter=1 [23] A. Altuntas, A. H. Baker, J. Baugh, G. Gopalakrishnan, and S. F. Siegel, \textquotedblleft{}Specification and Verification for Climate Modeling: Formalization Leading to Impactful Tooling,\textquotedblright{} Electron. Proc. Theor. Comput. Sci., vol. 432, pp. 60\textendash{}75, 2025, arXiv:2510.13425.\par\smallskip

\noindent\hangindent=1.6em\hangafter=1 [24] F. Rabbi, S. K. Saha, and J. Yang, \textquotedblleft{}Beyond Translation Accuracy: Addressing False Failures in LLM-Based Code Translation,\textquotedblright{} in Proc. 3rd ACM Int. Conf. AI-Powered Software (AIware \textquoteright{}26), 2026, doi: 10.1145/3805760.3814890.\par\smallskip

\noindent\hangindent=1.6em\hangafter=1 [25] I. M. Held and M. J. Suarez, \textquotedblleft{}A Proposal for the Intercomparison of the Dynamical Cores of Atmospheric General Circulation Models,\textquotedblright{} Bull. Amer. Meteor. Soc., vol. 75, pp. 1825\textendash{}1830, 1994.\par\smallskip

\noindent\hangindent=1.6em\hangafter=1 [26] Anthropic, \textquotedblleft{}Introducing Claude Sonnet 5.5,\textquotedblright{} Sep. 28, 2026. [Online]. Available: https://www.anthropic.com/claude-sonnet-5-5\par\smallskip

\noindent\hangindent=1.6em\hangafter=1 [27] J. Bradbury et al., \textquotedblleft{}JAX: composable transformations of Python+NumPy programs,\textquotedblright{} 2018. [Online]. Available: https://github.com/jax-ml/jax\par\smallskip

\noindent\hangindent=1.6em\hangafter=1
[28] P. Gentine, ``legoESM: A Differentiable Earth System Model
in JAX,'' software, 2026. [Online]. Available:
\url{https://github.com/climate-federation/legoESM}.
Accessed: Dec. 18, 2026.
\par\smallskip

\noindent\hangindent=1.6em\hangafter=1
[29] J. A. Caraballo-Vega,
``NexusATOM/nexus-atom-translate: 0.1.0,''
version 0.1.0, Zenodo, Dec. 19, 2026.
[Software]. doi: \url{https://doi.org/10.5281/zenodo.25418816}.
\par\smallskip

\noindent\hangindent=1.6em\hangafter=1
[30] J. A. Caraballo-Vega,
``NexusATOM/nexus-atom-geos: 0.2.0,''
version 0.2.0, Zenodo, Dec. 19, 2026.
[Software]. doi: \url{https://doi.org/10.5281/zenodo.25418818}.
\par\smallskip

\clearpage
\setcounter{figure}{0}
\setcounter{table}{0}
\setcounter{equation}{0}
\renewcommand{\thefigure}{S\arabic{figure}}
\renewcommand{\thetable}{S\arabic{table}}
\renewcommand{\theequation}{S\arabic{equation}}
\twocolumn[\begin{center}
{\large\bfseries Supplement to:\\
Executed Feedback, Verified Fidelity, and Retained Lessons:\\
Evaluating Agentic Translation of GEOS Dynamical-Core Routines\\
from Fortran to JAX with ATOM-Translate\par}
\end{center}\vspace{1em}]
This supplement describes the design, protocols, audits, and supporting studies referred to in the main text, and reports no experiments beyond them. Section, figure, table, and equation numbers prefixed with S refer to this supplement; references to the main text are written out.

\section*{S1. Architecture and roles}\label{s1.-architecture-and-roles}

Main text Sections \ref{main:architecture} and \ref{main:evaluation} state that ATOM-Translate separates proposing a translation from accepting it and names each role where it acts; this section adds the project context, the orchestration boundary, the full role catalog (Table S1), the model interface, the generation and repair loop (Figure S1, Equation S1), and the persistent record.

\subsection*{S1.1 Context: ATOM and the Nexus}\label{s1.1-context-atom-and-the-nexus}

The Nexus is an integrated community of NASA Earth system modeling efforts. Besides GEOS [10], it includes ModelE from the Goddard Institute for Space Studies, Estimating the Circulation and Climate of the Ocean (ECCO), the Land Information System (LIS), and the Ice-sheet and Sea-level System Model (ISSM). GEOS uses FV3, developed at NOAA\textquotesingle s Geophysical Fluid Dynamics Laboratory (GFDL), as its dynamical core [9].

ATOM is a technology investment in risk reduction. Its intended impact is to assess the science quality and explainability of new outputs. ATOM has two connected goals: agents that translate GEOS dynamical-core model elements, and orchestration that studies and connects translation agents with data-driven emulator workflows. This study evaluates the first. Scientific approval for use in a model remains with the modeling community.

\subsection*{S1.2 Agent platforms and organization}\label{s1.2-agent-platforms-and-organization}

General agent platforms such as OpenHands provide software-development execution and evaluation infrastructure [13]. Multi-agent behavior depends on how information is shared, how work is divided, and how results are assessed. Studies of debate and agent-system scaling stress these design choices and the need to compare against single-agent baselines [14], [15]. ATOM-Translate makes role selection explicit, so the same infrastructure runs with or without specialist agent review. That supports both application development and the controlled evaluation of agent configurations.

\subsection*{S1.3 Orchestration and component boundary}\label{s1.3-orchestration-and-component-boundary}

The external orchestrator is the State Machine Structured Agents framework [7], implemented in Stateful-Orchestration. It records the shared task state, the agent conversations, and the progress of the work, and it delegates translation tasks to ATOM-Translate while fully retaining provenance (main-text Figure 1). The request identifies the source routine, the candidate to inspect, the JAX target, the numerical policy, and the allowed work. The state-machine runner delegates it to the translation component, which binds it to a persistent job and collects the source and prior evidence for the first agent.

The orchestrator does not accept a translation on an agent\textquotesingle s word. An adapter between the orchestrator and ATOM-Translate checks completion against the component\textquotesingle s persistent result, not against a natural-language response. That result carries execution status and candidate status as separate fields, because a numerical evaluation can complete and still reject the candidate. The orchestrator can also retrieve a completed result without repeating the translation. An offline control without model inference tests these behaviors (Section S2.3).

We scripted the orchestrator\textquotesingle s decisions and ran them through the actual state-machine runner, while candidate generation and critique used live inference. This evaluates translation within a scripted orchestration workflow. It does not measure the ability of an autonomous planner to choose scientific objectives or allocate work, which will be presented in our next study.

Model knowledge, source-code references, and numerical test cases live in a GEOS repository, separate from the shared platform. A future model team can supply its own knowledge and tests and reuse the rest thanks to its modularity.

\subsection*{S1.4 Agent roles}\label{s1.4-agent-roles}

LLM-based agents are organized into seven base roles: one coordinator and six specialists (Table S1). The specialists locate source code and propose changes, analyze interfaces and dependencies, plan acceleration and profiling, review acceptance criteria, and challenge assumptions with counterexamples. A task selects only the roles it needs, and an optional eighth role proposes lessons from a completed run.

GEOSAgent coordinates the specialists within a GEOS engineering task, while the orchestrator coordinates the broader ATOM workflow. In the profile-guided case the orchestrator supplied scripted coordination, and the standalone GEOSAgent was not invoked. Optional repository or science-objective profiles add scoped reviewers without changing the base roles.

Repository and architecture assessments ground a proposed transformation in source and coupling context. ValidationAgent asks whether the acceptance criteria cover the scientific objective, and AdversarialAgent asks whether an incorrect implementation could nevertheless pass them. The AdversarialAgent is designed to challenge the sufficiency of the validation strategy by identifying potential false positives, untested edge cases, and discrepancies between numerical agreement and scientific fidelity. Performance and acceleration assessments address optimization only when the task and the evidence warrant it. Table S2 gives the roles each experiment used. The wider catalog is an architectural option, not a claim that every agent participated in every trial.

\begin{table*}[t]
\centering
\small
\caption{The seven base GEOS roles and an optional post-run curator. NOOA supplies typed reasoning; executed tools and domain review determine acceptance. Only task-selected roles run.}
\begin{tabular}{@{}>{\raggedright\arraybackslash}p{\dimexpr 0.3333\textwidth-1.3333\tabcolsep\relax}>{\raggedright\arraybackslash}p{\dimexpr 0.3333\textwidth-1.3333\tabcolsep\relax}>{\raggedright\arraybackslash}p{\dimexpr 0.3333\textwidth-1.3333\tabcolsep\relax}@{}}
\toprule
\textbf{Role} & \textbf{Responsibility} & \textbf{Evidence and boundary} \\
\midrule
GEOSAgent & Coordinates task-selected specialists and the bounded engineering workflow. & Passes source context, assessments, and proposals; reports recorded outcomes rather than certifying science. \\
RepositoryAgent & Locates relevant source and proposes changes to explicitly selected files. & Cites repository excerpts and preserves target paths and pre-change hashes. \\
ArchitectureAgent & Synthesizes interfaces and dependencies across the GEOS repository federation. & Distinguishes inspected coupling from hypotheses; a directory nesting is not a runtime call edge. \\
AccelerationAgent & Plans accelerator transformations, memory layout, halos, and synchronization. & Requires reference comparisons and hardware checks; GPU performance is not inferred from prose. \\
PerformanceAgent & Plans profiling and interprets supplied timing measurements. & Separates whole-command timings from kernel hotspots and requires comparable measurements. \\
ValidationAgent & Reviews numerical and scientific acceptance criteria. & Identifies gaps in precision, conservation, restart, and integration checks; does not execute them. \\
AdversarialAgent & Challenges source, candidate, and validation assumptions with counterexamples. & Requests negative controls and independent invariants; cannot weaken criteria or declare a test passed. \\
EvidenceCuratorAgent (optional) & Proposes a narrow lesson after a terminal translation result. & Cites allowlisted, hash-verified completed evidence; stages guidance for human review, without changing the current candidate or acceptance. \\
\bottomrule
\end{tabular}
\end{table*}

Domain knowledge enters as source excerpts, role instructions, and model-specific acceptance policies. A request to preserve mass communicates scientific intent. An executed mass comparison supplies evidence for the tested property. Well-formed responses and source citations alone cannot establish semantic correctness.

For the piecewise parabolic method (PPM) [16] routines, the GEOS adapter also derives a source-checked contract for array bounds, reconstruction axes, boundary branches, and active Fortran precision from pinned source and reference-harness bytes. The contract supplies line-cited context to later translations and no acceptance verdict. It was added after the reported trials and must be evaluated prospectively.

\subsection*{S1.5 Language-model interface}\label{s1.5-language-model-interface}

The agents reach a language model through NOOA [8], whose typed prediction methods build role-specific requests and validate returned structures. The model client is injected through NOOA\textquotesingle s UnifiedLLM interface. Changing the model or provider does not require redefining the roles, the orchestration contract, or the numerical evaluator. Provider-specific authentication, request formatting, and response handling belong to adapters below this interface. The trials used NOOA through a native inference adapter, which implements the same boundary and does not replace NOOA or become a required part of ATOM-Translate.

Model independence is an architectural property, not a claim that every model translates equally well. Each provider must meet the response contract, expose its supported limits, and undergo conformance tests. Reasoning quality, tool support, context capacity, latency, and usage reporting can differ.

In our experiments every role used the same model and reasoning setting. The roles therefore differ by instruction, not by independently trained expertise, and the experiments establish neither model-invariant results nor cross-provider superiority. Model identity and configuration are recorded as experimental variables; Section S3.5 gives the model requested in the workflow comparison.

\subsection*{S1.6 Generation, critique, and bounded repair}\label{s1.6-generation-critique-and-bounded-repair}

A translation attempt combines generation, optional review, and independent execution (Figure S1). The generator receives pinned source, a target interface, precision requirements, and constraints. Optional reviewers critique the candidate independently of one another within the configured sequence, and a revision call receives their text. Section S3.4 defines the four workflows that combine these steps in different ways.

\begin{figure*}[t]
\centering
\includegraphics[width=\textwidth,height=0.67\textheight,keepaspectratio]{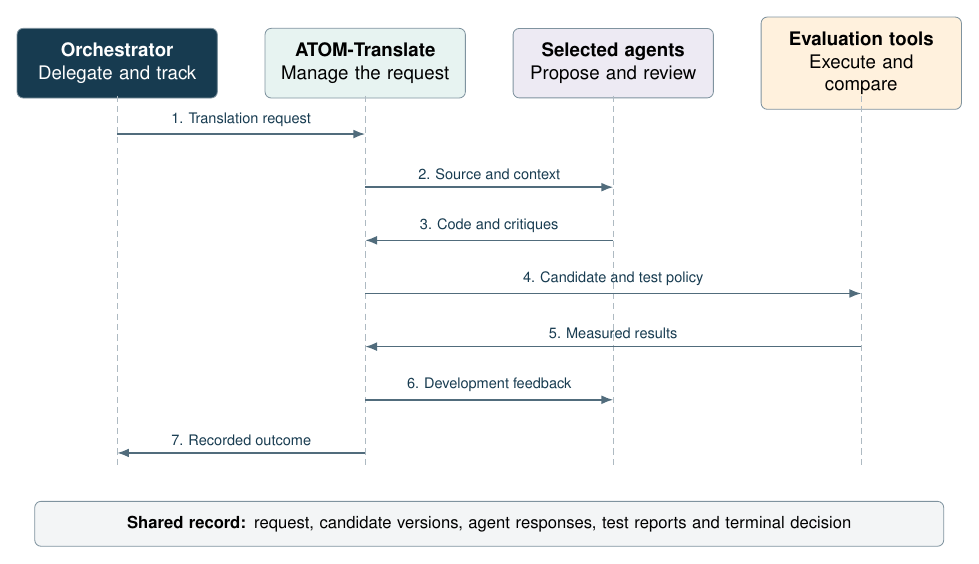}
\caption{The orchestration handoff in ATOM-Translate. The external framework delegates a translation; the component manages agent actions and independent evaluation, then returns a recorded result. Steps 2--6 repeat only as allowed by the configured workflow and limits. Final acceptance uses separate checks whose results are not fed back into candidate generation. The demonstrated orchestrator uses scripted decisions through the actual state-machine runner; translation and review use live inference.}
\end{figure*}

A proposal must satisfy a structured response contract and contain syntactically valid Python. These checks precede execution. Candidate bytes are saved unchanged and inspected before they enter the isolated numerical runner. Inspection records identify the reviewer and the candidate hash. No candidate source was manually corrected. An inspection that misses its deadline is recorded as a supervision
timeout, not as a numerical failure. Inspection deadlines are
included within the overall trial budget, and supervision timeouts
remain distinct from numerical rejection in the reported outcomes.

Let c\textsubscript{k} denote the candidate at attempt k and D the development set. After a failed numerical check, the feedback is given by Equation S1:

\begin{equation}
b_{k} = \left( \operatorname{pass}_{D}\left( c_{k} \right),\ \operatorname{failedIDs}_{D}\left( c_{k} \right) \right)\tag{S1}
\end{equation}

The implementation forwards at most 20 failed identifiers. A new generation may use the previous candidate and b\textsubscript{k}, but not oracle arrays or held-out outcomes. In the workflow comparison, k \ensuremath{\leq} 2.

A candidate that passes the development checks receives one held-out evaluation, which decides the final outcome. Held-out results are not fed back into generation. A held-out failure is terminal.

\subsection*{S1.7 Persistent state and evidence}\label{s1.7-persistent-state-and-evidence}

The orchestrator retains the broader workflow context. ATOM-Translate binds each request to a persistent job and retains the source versions, candidate code, evaluations, and terminal outcome.

Scientific workflow systems such as AiiDA [17] treat provenance as central, and PROV-AGENT [18] links agent prompts, responses, and decisions to workflow provenance. The record here has a narrower requirement. It must tie the accepted implementation to the exact candidate bytes, the reference executions, the information the agents saw as feedback, and the result returned to the orchestrator. It holds agent requests and responses, candidate versions, inspection decisions, and numerical observations (Figure S1). Source integrity checks connect the accepted implementation to the code that was evaluated.

Interrupted and failed calls remain visible in the record, not silently retried. Recovery tests cover interruptions and duplicate work, and uncertain outcomes remain visible for review. Contract and execution failures are retained rather than rewritten into successful responses. The returned result identifies the request, the execution status, the candidate status, and the evaluation evidence. Exact proposals, agent responses, test reports, and source hashes stay outside conversational state, so a researcher can inspect the full history while the orchestrator works from the compact result.

An instrumentation update, added after the reported trials, records each actual GEOS role execution as a hash-chained, content-free event with task and method identity, UTC times, status, usage, and input and output hashes. The Nexus adapter can forward those events into the state-machine event stream. These events do not retroactively supply timestamps for the archived trials. The archived trials therefore carry no event timestamps, and their presentation replays reconstruct the logical handoff order.

\section*{S2. Delegation and the offline control}\label{s2.-delegation-and-the-offline-control}

Main text Sections \ref{main:evaluation} and \ref{main:workflow-results} describe one PPM lineage and an offline control as evidence that the orchestrator reads the component\textquotesingle s recorded result rather than an agent\textquotesingle s claim; this section lists all reported experiments (Table S2), then gives that lineage (Figure S2) and the control.

\subsection*{S2.1 Experiments reported}\label{s2.1-experiments-reported}

Table S2 lists the experiments. The workflow comparison is the only controlled comparison. The others are mechanism demonstrations built on one lineage or a few.

\begin{table*}[t]
\centering
\small
\caption{Experiments reported in the main text and this supplement. Full designs are in the sections listed.}
\begin{tabular}{@{}>{\raggedright\arraybackslash}p{\dimexpr 0.2\linewidth-1.5\tabcolsep\relax}>{\raggedright\arraybackslash}p{\dimexpr 0.25\linewidth-1.5\tabcolsep\relax}>{\raggedright\arraybackslash}p{\dimexpr 0.34\linewidth-1.5\tabcolsep\relax}>{\raggedright\arraybackslash}p{\dimexpr 0.21\linewidth-1.5\tabcolsep\relax}@{}}
\toprule
\textbf{Experiment} & \textbf{Design} & \textbf{Roles used} & \textbf{Section} \\
\midrule
PPM handoff & One PPM lineage, scripted orchestrator & Repository, Validation, Adversarial & S2.2 \\
\arrayrulecolor{black!25}\specialrule{0.3pt}{4pt}{4pt}\arrayrulecolor{black}
Offline control & Same handoff, no model inference & None & S2.3 \\
\arrayrulecolor{black!25}\specialrule{0.3pt}{4pt}{4pt}\arrayrulecolor{black}
Workflow comparison & Five tasks, four workflows, 28 trials & Repository in all; Validation and Adversarial in the specialist-team workflow & Main text Sections \ref{main:workflow-methods} and \ref{main:workflow-results}; S3.4, S4 \\
\arrayrulecolor{black!25}\specialrule{0.3pt}{4pt}{4pt}\arrayrulecolor{black}
Repair studies & Coupled transport, authored mutations, three studies of eight trials & Architecture, Validation, Adversarial, Repository & S6 \\
\arrayrulecolor{black!25}\specialrule{0.3pt}{4pt}{4pt}\arrayrulecolor{black}
Initial acceleration & PPM small tiles, six timing runs & Acceleration & Main text Sections \ref{main:performance-methods} and \ref{main:performance-results}; S7.1 \\
\arrayrulecolor{black!25}\specialrule{0.3pt}{4pt}{4pt}\arrayrulecolor{black}
Profile-guided case & PPM, two tile sizes, four timing blocks & Repository, Validation, Adversarial, then Performance and Acceleration; curator afterward & Main text Sections \ref{main:performance-methods}--\ref{main:lesson-methods} and \ref{main:performance-results}--\ref{main:lesson-results}; S7.2, S8 \\
\arrayrulecolor{black!25}\specialrule{0.3pt}{4pt}{4pt}\arrayrulecolor{black}
Setup-lesson test & copy\_corners, fixed JAX code, three guidance arms of three runs & One NOOA agent choosing the interpreter & Main text Sections \ref{main:lesson-methods} and \ref{main:lesson-results}; S8.3 \\
\bottomrule
\end{tabular}
\end{table*}

\subsection*{S2.2 PPM handoff}\label{s2.2-ppm-handoff}

A GEOS PPM case tests the complete handoff (Figure S2). The state-machine runner delegated the pinned Fortran routines to ATOM-Translate. A repository agent generated JAX code, validation and adversarial agents identified indexing risks, and the repository agent revised the candidate.

The revised code passed all 1,368 development and 1,368 held-out comparisons. The maximum held-out error was 1.19 \ensuremath{\times} 10\textsuperscript{-7} in single precision and zero in double precision. A retrospective evaluation of the unchanged initial code found 24 development failures. These results suggest that critique-driven refinement contributed to improved numerical fidelity, although the experimental design does not establish whether a single agent receiving equivalent feedback could have achieved comparable results.

\begin{figure*}[t]
\centering
\includegraphics[width=\textwidth,height=0.67\textheight,keepaspectratio]{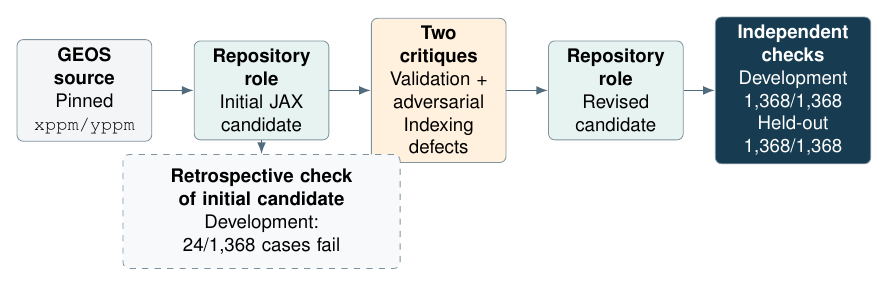}
\caption{Observed source-to-JAX PPM translation through the stateful orchestration handoff. The dashed branch is a separate post-hoc evaluation, not feedback available during the registered run. The reviewed revision passed both frozen splits; one candidate lineage does not establish a population-level advantage of multi-agent work.}
\end{figure*}

\subsection*{S2.3 Offline control}\label{s2.3-offline-control}

An offline control ran the same handoff without model inference. It rejected an unsupported success claim, accepted a numerically checked implementation, and returned the unchanged terminal result on repetition. The control adds no translation success. It tests whether the orchestrator distinguishes a completed action from an accepted scientific result.

These results show that the handoff works as designed for one lineage. They do not establish full-model fidelity. The orchestrator was scripted, so they say nothing about autonomous planning. The tutorials let readers inspect the complete GEOS handoff and reproduce the recorded numerical and timing analyses before starting a new translation (Software, evidence, and reproducibility).

\section*{S3. Protocol and acceptance criteria}\label{s3.-protocol-and-acceptance-criteria}

Main text Sections \ref{main:evaluation}--\ref{main:performance-methods} state the reference, the PPM tolerances, the split rules, and the check count per task; this section adds the verification levels the study addresses, the task domains (Table S3), the acceptance and physical criteria (Equations S2 to S4), the workflows and cohort design, the trial limits, and the runtime.

\subsection*{S3.1 Verification levels}\label{s3.1-verification-levels}

Domain-specific languages (DSLs) are one route to modernization. In the ICON dynamical core, GT4Py, a Python DSL, separates numerical formulation from hardware-specific execution while retaining a Fortran integration context, and the work shows the need for testing beyond isolated numerical kernels [1]. ATOM-Translate takes a second route: candidates are generated directly from Fortran into JAX, with no intermediate DSL. That choice puts validation responsibility on explicit interfaces and executable tests, because agent instructions and domain profiles can convey scientific context but cannot replace a compiler\textquotesingle s formal semantics, transformation rules, or guarantees.

We distinguish three levels of verification: software execution, finite-domain numerical behavior, and model-level scientific behavior. KernelBench evaluates functional correctness and performance for generated GPU kernels [11], which is one level of evidence for an ESM. Climate reproducibility testing may need ensembles and statistical criteria when bitwise identity is neither expected nor sufficient [2]. This study evaluates the first two levels for selected routines, which keeps a unit-test pass from being read as climate equivalence.

Model-level behavior is untested, although the FESOM2 port shows that it is attainable when each stage has a suitable acceptance criterion [12]. For GEOS, the next steps are integrated dynamical-core benchmarks such as Held--Suarez experiments [25], ensemble statistics, gradient checks, and restart and distributed-execution tests.

\subsection*{S3.2 Tasks}\label{s3.2-tasks}

We study five tasks from the GEOS-ESM FV3 repository at revision 019ce53fa646 (Table S3). Original Fortran routine bodies are compiled with standalone input and output wrappers, bounds checks, and no fast-math transformations. The compiled Fortran is the reference: the pinned numerical implementation, not an independently rewritten approximation. Effective precision settings, including -fdefault-real-8 and -fdefault-double-8 for the float64 reference, accompany translation requests.

\begin{table*}[t]
\centering
\small
\caption{Task domains and checks per split. Every split covers float32 and float64; numerical cases are nested within agent trials.}
\begin{tabular}{@{}>{\raggedright\arraybackslash}p{\dimexpr 0.18\textwidth-1.3333\tabcolsep\relax}>{\raggedright\arraybackslash}p{\dimexpr 0.67\textwidth-1.3333\tabcolsep\relax}>{\raggedright\arraybackslash}p{\dimexpr 0.15\textwidth-1.3333\tabcolsep\relax}@{}}
\toprule
\textbf{Task} & \textbf{Principal dependencies or constraints} & \textbf{Checks} \\
\midrule
PPM & Directional reconstruction, order and boundary branches & 1,368 \\
fillz & Vertical tracer redistribution, mass and feasible positivity & 14 \\
pert\_ppm & Local limiter, nonpositive-cell and flat-state behavior & 16 \\
fill\_gfs & Sequential vertical transfers and column mass & 20 \\
fv\_tp\_2d & Coupled transport, periodic halos, optional mass flux & 128 \\
\bottomrule
\end{tabular}
\end{table*}

The first task combines xppm and yppm, the two directional piecewise-parabolic reconstruction routines [16]. Its development and held-out splits each contain 1,368 checks spanning 19 order settings, two axes, three qualified boundary configurations, two precisions, and six field families. The axes are correlated variants, not independent algorithm replications.

The second task, fillz, redistributes negative tracer mass vertically. Each split contains 14 checks across seven input families and two precisions, with distinct column, level, and tracer shapes.

A prospectively specified extension adds three tasks. The local pert\_ppm limiter operates elementwise. The fill\_gfs routine performs two sequential, pressure-weighted vertical sweeps. The coupled fv\_tp\_2d task computes directional intermediate states and combines four reconstruction calls. This progression is a structural complexity rubric, not a statistically established difficulty ranking. All tasks belong to related FV3 source families.

The coupled domain is restricted to a periodic uniform Cartesian grid, nested=true, grid\_type=3, no damping, and orders 1, 5, 8, and 10, including both optional mass-flux branches. The original fv\_tp\_2d, xppm, yppm, pert\_ppm, and corner-copy routine bodies are retained. An unreachable damping dependency terminates with an error if called. Development and held-out physical grids are 6 \ensuremath{\times} 8 and 9 \ensuremath{\times} 7, respectively, with three periodic halo cells. This is coupled routine evaluation, not a full cubed-sphere or GEOS integration.

\subsection*{S3.3 Numerical and physical acceptance}\label{s3.3-numerical-and-physical-acceptance}

Agents may propose changes or request development tests. They do not choose the final reference or redefine a passing result. For candidate output \ensuremath{\hat y} and Fortran-reference output y, acceptance requires valid identities, shapes, precision, finite values, and Equation S2:

\begin{equation}
\left| {\hat{y}}_{i} - y_{i} \right| \leq a_{p} + r_{p}\,\left| y_{i} \right|\quad\text{for every tested element }i\tag{S2}
\end{equation}

For PPM, a\textsubscript{p} = r\textsubscript{p} is 2 \ensuremath{\times} 10\textsuperscript{-12} in float64 and 3 \ensuremath{\times} 10\textsuperscript{-6} in float32. For fillz, the values are 3 \ensuremath{\times} 10\textsuperscript{-12} and 8 \ensuremath{\times} 10\textsuperscript{-6}, and the three extension tasks use 3 \ensuremath{\times} 10\textsuperscript{-12} and 1.5 \ensuremath{\times} 10\textsuperscript{-5}. These tolerances are frozen before generation and cannot be relaxed by an agent.

Physical checks are defined independently of reference agreement. They test properties such as mass conservation and flat-state preservation where a task defines them. For a vertical tracer column with positive pressure weights \ensuremath{\Delta}p\textsubscript{k}, the mass residual and scale are given by Equation S3:

\begin{equation}
R_{M} = \sum_{k}^{}\left( {\hat{q}}_{k} - q_{k} \right)\,\Delta p_{k},\quad\quad S_{M} = \sum_{k}^{}\left| q_{k} \right|\,\Delta p_{k}\tag{S3}
\end{equation}

The evaluator requires \textbar R\textsubscript{M}\textbar{} \ensuremath{\leq} a\textsubscript{p} + r\textsubscript{p} S\textsubscript{M}. Positivity is required only where the routine\textquotesingle s input domain supports it, because an insufficient inventory cannot generally be made nonnegative while conserving mass. Limiter checks include nonpositive-cell flattening, opposite-signed perturbations where applicable, and flat-state preservation. Transport checks include periodic flux continuity, constant-field preservation, and global conservation under the discrete flux-divergence update. These predicates test selected scientific properties, not complete physical validity.

The original Fortran oracle runs outside the candidate process. Candidates receive inputs and return bounded outputs, and the parent evaluator performs comparisons and assigns outcomes. The final indicator is given by Equation S4:

\begin{equation}
A(c) = G(c) \land V_{D}(c) \land V_{H}(c)\tag{S4}
\end{equation}

Here G denotes satisfied protocol and execution gates, and V\textsubscript{D} and V\textsubscript{H} denote development and held-out acceptance. A finite set of successful comparisons is not a proof of program equivalence. Distinct seeds, input dimensions, and numerical fingerprints separate the two splits, and only development feedback enters repair. The evaluator tests software execution and finite-domain numerical behavior, not model-level scientific behavior (Section S3.1).

\subsection*{S3.4 Workflows and cohort design}\label{s3.4-workflows-and-cohort-design}

The principal comparison contains 16 trials: PPM and fillz, four workflows, and two repetitions. The extension contains 12 trials: three additional tasks, the same workflows, and one repetition. The extension was selected after observing the first comparison, but its task definitions, evaluation code, and trial order were frozen before extension generation. We report the cohorts separately and use their aggregate only descriptively. Artifact identifiers are supplied by the reproduction guide.

The four workflows are: (1) one-shot generation with one candidate; (2) single-agent generation with numerical repair and at most two candidates; (3) generation, two general self-reviews, and revision, with at most two candidate rounds; and (4) generation, ValidationAgent and AdversarialAgent reviews, and revision, also with at most two rounds. RepositoryAgent supplies generation and revision. The last two workflows share a four-call round structure and differ in reviewer instructions.

All roles use the same requested model and receive common source, interface, precision context, and acceptance policy.

\subsection*{S3.5 Trial limits, model, and runtime}\label{s3.5-trial-limits-model-and-runtime}

Every trial permits at most eight physical inference calls and 1,800 seconds. Per-call timeouts are 600 seconds. Source-inspection deadlines are 120 seconds in the principal comparison and 600 seconds in the extension, within the overall limit. These limits were established to test ATOM-Translate\textquotesingle s ability to produce numerically accepted implementations under bounded inference and execution budgets.

Failed and interrupted calls consume reservations. Numerical development failures may trigger repair, and protocol errors and candidate execution exceptions terminate the frozen workflow. A held-out failure is terminal. Early success ends a trial, so equal ceilings do not imply equal realized compute.

The trials request gpt-6-sol with medium reasoning through NOOA 0.0.10 and a native inference adapter. The recorded software environment includes Python 3.13.1, JAX 0.8.0 with a CPU backend, NumPy 2.5.3, and GNU Fortran. Full dependency, compiler, and platform specifications accompany the experimental artifacts. Scripted orchestration decisions are executed through the pinned State Machine Structured Agents implementation, while candidate generation and critique rely on live model inference. Authentication mechanisms are incidental to the architecture.

We measure terminal acceptance, failure category, physical calls, and reported input-plus-output tokens. Tokens exclude implementation and supervising-assistant work. Call limits are durable, and the transport does not enforce a hard token ceiling. Wall time includes inspection and numerical evaluation and is not a kernel-performance measure.

\subsection*{S3.6 Qualification, isolation, and earlier studies}\label{s3.6-qualification-isolation-and-earlier-studies}

Qualification checks exact routine extraction, disjoint inputs, both-precision Fortran execution, and invariant rejection of deliberately corrupted outputs. Separate negative controls reject zero-output translations, a candidate oracle-read attempt, mass-changing clipping, and an unexecuted orchestration success claim.

Candidate inspection is performed by the supervising assistant and recorded against exact source hashes. The local isolation profile restricts filesystem, network, and process access, with CPU, wall-time, and output bounds, and a hard RAM limit is not verified. This is supervised research execution.

\section*{S4. Workflow comparison in detail}\label{s4.-workflow-comparison-in-detail}

Main text Section \ref{main:workflow-results} reports acceptance and calls per workflow (main-text Table 1) and the within-trial repairs; this section adds every registered outcome and the measured inference effort by task (Figure S3), with the reasoning behind each caveat. The design is in Sections S3.4 and S3.5.

\subsection*{S4.1 Registered outcomes}\label{s4.1-registered-outcomes}

All 28 registered trials finished (Figure S3). Numerical repair, self-review, and the specialist team each accepted seven of seven translations across the two cohorts (main-text Table 1). One-shot generation accepted three of seven. Its other outcomes comprise one held-out numerical rejection, one candidate array-shape failure, and two supervision timeouts.

Executed feedback produced three observed repair trajectories. In PPM, the second single-agent repair trial reduced development failures from 96 of 1,368 to zero, and the second specialist-team trial reduced 160 failures to zero. In coupled transport, single-agent repair reduced two of 128 failures to zero. Each repaired final candidate then passed its held-out split. These are within-trial improvements, not estimates of a population treatment effect.

The one-shot PPM numerical rejection is also informative. Its development pass was followed by 28 held-out failures, so passing feedback-visible cases alone does not establish acceptance.

\begin{figure*}[t]
\centering
\includegraphics[width=\textwidth,height=0.67\textheight,keepaspectratio]{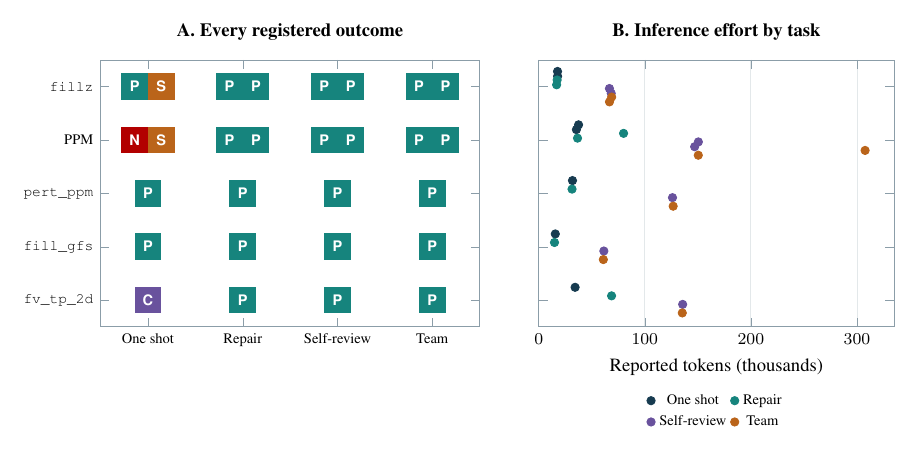}
\caption{Acceptance and measured inference effort across five related FV3 tasks. P: accepted; N: held-out numerical rejection; S: supervision timeout; C: candidate runtime failure. PPM and fillz have two repetitions per arm; extension tasks have one. Each effort point is one trial, including failed trials. Two delayed numerical audits passed but do not replace the S outcomes.}
\end{figure*}

\subsection*{S4.2 Measured outcomes across agent configurations}\label{s4.2-measured-outcomes-across-agent-configurations}

There are seven matched task and repetition blocks comparing the specialist team with self-review: seven acceptance ties, no specialist wins, and no specialist losses. The sample neither establishes a specialist advantage nor proves equivalence.

Single-agent numerical repair obtains the same observed acceptance using nine calls, compared with 28 for self-review and 32 for the specialist team. Across all workflows, the study uses 76 calls and 2,128,983 reported tokens. Differences in prompt length and retries are reflected in measured costs, not hidden by a common call ceiling.

The simpler limiter and sequential tracer-filling extension tasks pass in all four workflows. Coupled transport fails one-shot but passes with each feedback and review workflow. This pattern motivates further study of task structure, but one observation per extension arm cannot establish that task complexity favors multiple agents. The strongest tested single-agent baseline also succeeds on coupled transport.

No typed agent-communication failure occurs in the 28-trial cohort. The array-shape failure arises inside generated code, and the two timeouts arise at the supervision gate. The orchestrator was common to all workflows, so the results do not isolate its contribution.

\section*{S5. Audits}\label{s5.-audits}

Main text Section \ref{main:workflow-results} reports the timeout and paired-review audits, and Section \ref{main:performance-results} summarizes the arithmetic audit; this section gives the design and results of all three, including the arithmetic audit\textquotesingle s expressions (Equations S5 and S6).

The retained record made three audits possible. All three use no new model calls and do not replace registered outcomes.

\subsection*{S5.1 Supervision-timeout audit}\label{s5.1-supervision-timeout-audit}

Unchanged candidates retained by the two supervision-timeout trials were evaluated after delayed inspection. Both passed, although their registered outcomes remain timeouts.

\subsection*{S5.2 Paired review audit}\label{s5.2-paired-review-audit}

The exact first proposal and its first revision were evaluated on both splits for all six reviewed extension trials. Selection includes self-review and specialist-team workflows irrespective of outcome. All six initial proposals pass both splits before review, and all six first revisions also pass.

Review changes source, but no acceptance rescue is observed in these cases. A successful reviewed translation is therefore not evidence that review caused the success.

\subsection*{S5.3 Controlled arithmetic audit}\label{s5.3-controlled-arithmetic-audit}

A controlled arithmetic audit copies an accepted coupled-transport candidate and changes exactly two transverse-update expressions from source-order evaluation to a factored form. The mutation, candidate hashes, and split identities are recorded before execution. It is an explicitly authored mutation, not an additional generated translation.

For a constant transverse transport coefficient c, the source-order expression (Equation S5) and the factored expression (Equation S6) are

\begin{equation}
q'_{\mathrm{source}} = \left( q + cF_{L} \right) - cF_{R}\tag{S5}
\end{equation}

\begin{equation}
q'_{\mathrm{factored}} = q + c\,\left( F_{L} - F_{R} \right)\tag{S6}
\end{equation}

They are algebraically equivalent over real arithmetic but need not produce identical finite-precision intermediate states. The audit replaces these expressions in both directional intermediate transports and leaves the remaining candidate code unchanged.

The source-order control passes all 128 development and 128 held-out checks with zero recorded discrepancy. The factored copy fails two development and six held-out numerical checks while passing every frozen physical-invariant check. All failures occur for order 5 and discontinuous fields, and the held-out failures include four float32 and two float64 cases.

The largest held-out absolute flux difference is 2.2371709347 \ensuremath{\times} 10\textsuperscript{-3}. The case with the largest held-out discrepancy has zero difference in the global scalar increment even though a local flux changes. The field-level data remain in the archived arithmetic audit.

The audit establishes sensitivity to these two arithmetic replacements in the qualified implementation and workload. It does not identify a new physical parameterization, prove long-horizon climate impact, or establish that either form is scientifically preferable outside the frozen reference policy.

\section*{S6. Repair studies}\label{s6.-repair-studies}

Main text Section \ref{main:architecture} names the repair studies without reporting their results; this section gives the three eight-trial studies, the counterexample trace from the first (Figure S4), the replication with corrected interfaces (Table S4), and the study of interacting defects (Equation S7).

\subsection*{S6.1 Overview}\label{s6.1-overview}

Three small repair studies showed that agents need interpretable evidence. The first accepted three of eight trials and exposed interface defects (Section S6.2). A repeat with corrected interfaces accepted seven of eight, and a third study with interacting authored defects accepted all eight. None adds an independent translation or shows a team advantage.

\subsection*{S6.2 Shared-proposal pilot and counterexample trace}\label{s6.2-shared-proposal-pilot-and-counterexample-trace}

A separate, prospectively registered eight-trial pilot asks whether role-conditioned workers can produce executable counterexamples. Every workflow receives the same starting proposal, original Fortran, interface, checklist, and bounded probe API. Two starting states are used: the accepted coupled-transport candidate and its previously authored arithmetic mutation.

Four workflows each receive four inference calls: general repair, checklist-guided general repair, four independent proposals, and architecture--validation--adversarial--repository roles. Each role is an instruction to the same NOOA worker class and model. The pilot therefore tests a narrow intervention and retention mechanism, not fresh translation, independent model families, or the complete set of seven base roles.

The trusted executor converts data-only requests into 6-by-8 periodic tests, and agents cannot choose the oracle or tolerances. Four constant-field smoke cases pass for both starting states. Sequential workers receive prior reports and accumulated probes, and independent proposals receive the initial context separately and select the first development-passing proposal. The independent 128-case final split remains withheld.

All eight outcomes are retained: three accept the mutated case after repair, four terminate on a probe-contract error, and one terminates on a proposal-contract error. The pilot consumes 28 physical calls and 986,000 reported tokens. General repair, independent proposals, and the team each correct the mutation, and all four control-case workflows terminate at contracts. Those terminations do not establish that the already accepted control is numerically wrong.

The team mutation trial provides the evidence-to-repair trace in Figure S4. The authored arithmetic-order change had passed four smoke checks but differed from the Fortran reference on more discriminating cases. The architecture role identifies the arithmetic-order discrepancy and requests four probes. One float32, order-5 signed discontinuous-field probe fails with maximum absolute flux error 7.9712868 \ensuremath{\times} 10\textsuperscript{-3} while all smoke and physical checks pass.

Validation expands the accumulated suite to eight probes, retaining the same failure. The adversarial role restores source-order arithmetic, and all nine accumulated probes then pass. Repository review expands the suite to 13 passing probes, and the selected candidate passes all 128 final cases.

This is one observed collaboration, not a team-only result: general repair and independent proposals also corrected the mutation before receiving failing-probe feedback. It used four sequential workers on one model.

\begin{figure*}[t]
\centering
\includegraphics[width=\textwidth,height=0.67\textheight,keepaspectratio]{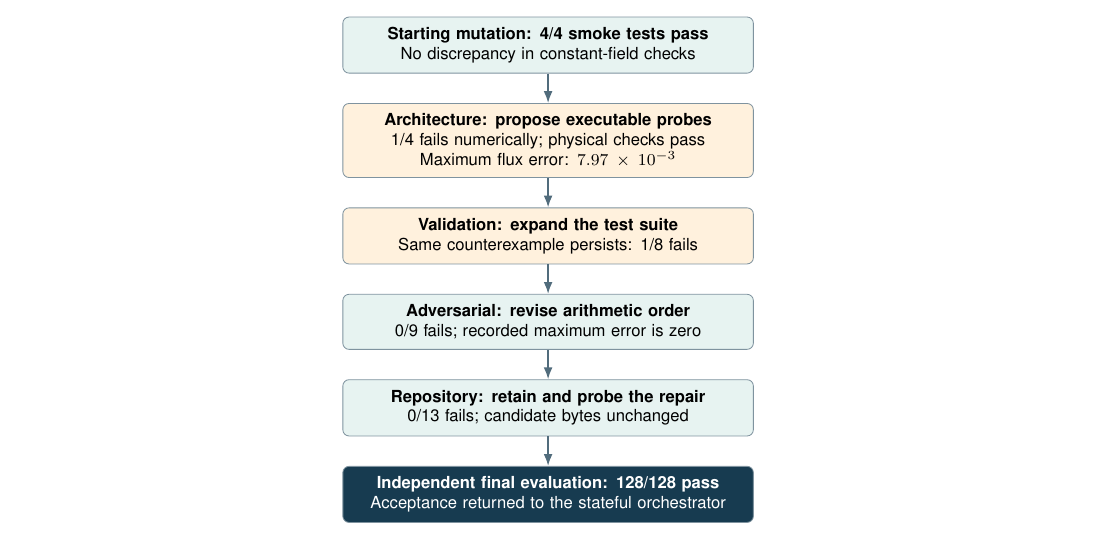}
\caption{An observed role-conditioned NOOA collaboration in the worked example. Ratios count executed cases within this one trial, not independent agent-study observations. One unique failing probe persists across the first two actions. The starting defect was authored before the pilot; general repair and independent proposals also correct it. The trace demonstrates executable collaboration without establishing comparative superiority.}
\end{figure*}

The contract failures reveal two interface defects. The combined Courant bound was enforced by a validator but absent from the agent-visible schema, and the independent workflow required complete source while its output schema permitted null. A subsequent revision exposes the bound and gives null the same explicit retain-source meaning in every workflow.

The revision also returns probe parameters beside their identifiers, because a later role could not map a failed hash back to its request. Nineteen focused tests verify these interface behaviors and the existing controls. A separately registered replication evaluates the revised interface, and the original failures remain unchanged.

\subsection*{S6.3 Prospective replication with corrected interfaces}\label{s6.3-prospective-replication-with-corrected-interfaces}

A new eight-trial registration repeats every starting-state and workflow pair with the corrected interfaces, a newly randomized order, and unchanged source, model, tools, call ceilings, and final split. It accepts seven of eight cases using 30 calls and 1,101,903 reported tokens (Table S4). The previous Courant-domain and null-retention failures do not recur. All four workflows retain the valid control. General repair, checklist-guided repair, and the role team also correct the arithmetic mutation.

\begin{table*}[t]
\centering
\small
\caption{Separate shared-proposal pilots: accepted trials and corrected-pilot effort. Each workflow receives one valid control and one authored mutation; these are repeated cases, not new translations.}
\begin{tabular}{@{}>{\raggedright\arraybackslash}p{\dimexpr 0.25\textwidth-1.5\tabcolsep\relax}>{\raggedright\arraybackslash}p{\dimexpr 0.25\textwidth-1.5\tabcolsep\relax}>{\raggedright\arraybackslash}p{\dimexpr 0.25\textwidth-1.5\tabcolsep\relax}>{\raggedright\arraybackslash}p{\dimexpr 0.25\textwidth-1.5\tabcolsep\relax}@{}}
\toprule
\textbf{Workflow} & \textbf{Original} & \textbf{Corrected} & \textbf{Corrected tokens} \\
\midrule
General repair & 1/2 & 2/2 & 297,745 \\
Checklist & 0/2 & 2/2 & 296,623 \\
Independent & 1/2 & 1/2 & 208,500 \\
Role team & 1/2 & 2/2 & 299,035 \\
\bottomrule
\end{tabular}
\end{table*}

The remaining independent-proposal trial terminates at a different boundary. The inference stream contains introductory prose followed by a structured response, whereas the transport parser requires exactly one assistant message. A subsequent parser revision accepts prose before one unambiguous terminal JSON object while retaining rejection of tools, incomplete turns, invalid usage, unexpected errors, and competing payloads.

Offline replay of the original response passes parsing, typed-action validation, and Python syntax checks without changing source or rerunning the trial. Forty-two focused tests pass, and one existing opt-in sandbox test is skipped. The registered outcome remains a failure.

Fresh inference and simultaneous interface changes preclude causal attribution to any single fix, and seven observed acceptances are evidence of exercised contracts, not a general reliability guarantee.

\subsection*{S6.4 Repair under interacting defects}\label{s6.4-repair-under-interacting-defects}

A further prospective comparison introduces four explicitly authored mutations of the accepted coupled-transport implementation. The first omits the x-direction mass-scaling factor, and the second uses the outer reconstruction order for an inner order-10 calculation that requires order 8. The third combines these defects, and the fourth additionally introduces the two arithmetic reassociations from the earlier audit (Section S5.3).

Each source is assigned to general sequential repair and the four-role team with the same model, tools, checklist, four-call ceiling, and numerical policy. The eight-trial protocol was revised before any compound-study inference to include the transport fix, and its superseded registration remains visible with all trials unrun. Sources, trial order, and limits were unchanged.

Offline qualification finds 64, 16, 72, and 75 reference failures out of 128 cases, respectively. All four starting candidates pass the constant-field smoke tests and every existing transport-invariant check. This gap is consistent with the structure of periodic finite-volume transport, for which in exact arithmetic Equation S7 holds:

\begin{equation}
\sum_{i,j}^{}\left( \Delta_{i}F_{ij}^{x} + \Delta_{j}F_{ij}^{y} \right) = 0\tag{S7}
\end{equation}

Periodic flux perturbations can therefore preserve the global budget while altering local updates. The tested periodic-continuity, conservation, and constant-field predicates constrain the operator without uniquely identifying it. These tests expose the need for reference fidelity alongside physical invariants. They do not discover a new physical parameterization.

The final split is reused from the earlier study and remains unavailable to inference. The four mutations share a parent implementation, and defect count is a construction label rather than a validated difficulty scale. We therefore interpret paired outcomes descriptively, without pooling them with fresh translations or treating the 128 numerical cases as independent agent trials.

Both workflows repair all four starting implementations, yielding eight acceptances in eight trials and four paired ties. They consume 32 calls and 1,195,586 reported tokens: 597,235 for general repair and 598,351 for the role team. Equal call ceilings therefore produce similar but nonidentical measured inference effort in this comparison.

In every trial, the final accepted source hash is already present after the first action, and subsequent actions retain those exact bytes. Final acceptance evaluates that unchanged source against all 128 reference cases. The records therefore distinguish proposing a correction from reviewing and retaining it. These paired outcomes characterize the tested configurations and do not establish an advantage for either workflow on other tasks.

\section*{S7. Performance protocol}\label{s7.-performance-protocol}

Main text Section \ref{main:performance-results} reports the profile-guided timing result and summarizes the initial acceleration case, with protocols in Section \ref{main:performance-methods}; this section gives the initial case with its measured result (Figure S5) and the timing protocol for both cases (Table S5).

\subsection*{S7.1 Initial acceleration case}\label{s7.1-initial-acceleration-case}

In an initial acceleration case, the acceleration role revised a numerically accepted JAX translation. Both versions passed the held-out checks, but six order-balanced CPU timing runs gave baseline-to-revised ratios from 0.95 to 1.12, with a median of 1.03 (Figure S5). That spread crosses parity and cannot support a speedup claim, and both versions were slower than compiled Fortran on these small tiles. Measured performance, not a generic request to optimize, became the input to the profile-guided case (main text Sections \ref{main:performance-methods} and \ref{main:performance-results}).

\begin{figure*}[t]
\centering
\includegraphics[width=\textwidth,height=0.67\textheight,keepaspectratio]{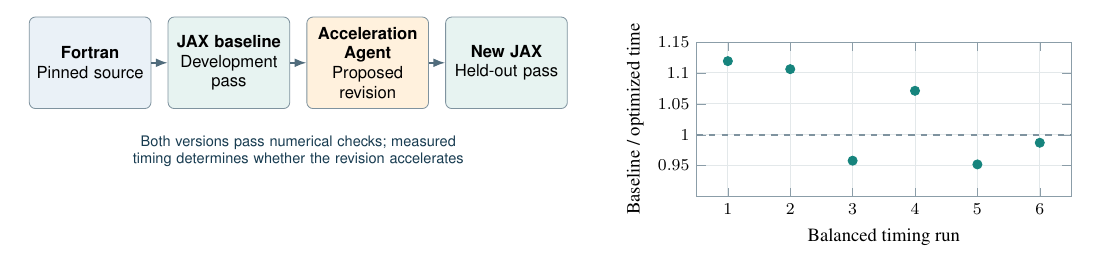}
\caption{A complete translation-to-acceleration handoff (left) and its measured CPU result (right). Values above one favor the optimized candidate; values below one favor the baseline. The six points are independent, order-balanced benchmark runs summarized across eight small PPM configurations, not six translation trials. Their spread crosses parity; numerical acceptance must not be presented as a speedup.}
\end{figure*}

\subsection*{S7.2 Timing protocol}\label{s7.2-timing-protocol}

Performance is the ratio of execution times on one CPU host, measured in order-balanced paired blocks (Table S5). In the initial acceleration case, the ratio is baseline JAX time divided by revised JAX time, so values above one favor the revision. In the profile-guided case, the ratio is compiled Fortran time divided by JAX time, so values above one favor JAX.

The timings are steady component timings with resident inputs. They exclude JAX compilation, data transfer, and full-model overhead, and they are not GPU or whole-model measurements.

In the profile-guided case, a registered criterion requires the minimum ratio over every primary case in every timing block to exceed 1.01. The primary cases are the four conditions (float32 and float64, x and y directions) on 512 \ensuremath{\times} 128 tiles, and the 256 \ensuremath{\times} 64 tiles are diagnostic. The decision uses the minimum ratio, not the medians displayed in main-text Figure 4.

Because the corrected follow-up was designed after an earlier failure, it is a mechanism demonstration and not an independent replication. It does not show that multiple agents outperform a matched single agent.

\begin{table*}[t]
\centering
\small
\caption{Timing protocols for the two performance cases.}
\begin{tabular}{@{}>{\raggedright\arraybackslash}p{\dimexpr 0.17\linewidth-1.6\tabcolsep\relax}>{\raggedright\arraybackslash}p{\dimexpr 0.2\linewidth-1.6\tabcolsep\relax}>{\raggedright\arraybackslash}p{\dimexpr 0.25\linewidth-1.6\tabcolsep\relax}>{\raggedright\arraybackslash}p{\dimexpr 0.15\linewidth-1.6\tabcolsep\relax}>{\raggedright\arraybackslash}p{\dimexpr 0.23\linewidth-1.6\tabcolsep\relax}@{}}
\toprule
\textbf{Case} & \textbf{Tiles and conditions} & \textbf{Timing design} & \textbf{Ratio} & \textbf{Reported range} \\
\midrule
Initial acceleration & Eight small PPM configurations & Six independent, order-balanced CPU runs & Baseline time / revised time & 0.95 to 1.12, median 1.03 \\
\arrayrulecolor{black!25}\specialrule{0.3pt}{4pt}{4pt}\arrayrulecolor{black}
Profile-guided, diagnostic & 256 \ensuremath{\times} 64; four conditions & Four order-balanced paired CPU blocks, medians shown & Fortran time / JAX time & 0.326 to 0.675 after revision \\
\arrayrulecolor{black!25}\specialrule{0.3pt}{4pt}{4pt}\arrayrulecolor{black}
Profile-guided, primary & 512 \ensuremath{\times} 128; four conditions & Four order-balanced paired CPU blocks & Fortran time / JAX time & Minimum 1.526 after revision against 1.01 registered; 0.334 worst before revision \\
\bottomrule
\end{tabular}
\end{table*}

\section*{S8. Evidence curation in detail}\label{s8.-evidence-curation-in-detail}

Main text Sections \ref{main:lesson-methods} and \ref{main:lesson-results} describe the curation pathway, its qualification gate, and the one staged lesson (main-text Figure 5); this section adds the agent contributions in the case that produced the lesson (Table S6), the kinds of lesson the pathway is meant to capture, the gate\textquotesingle s stages (Table S7), and detail on the early guidance test (Section S8.3, Table S8).

\subsection*{S8.1 Agent contributions in the profile-guided case}\label{s8.1-agent-contributions-in-the-profile-guided-case}

Table S6 lists what each model-agent role contributed in the profile-guided GEOS case and where that contribution is retained.

\begin{table*}[t]
\centering
\small
\caption{Agent contributions in the profile-guided GEOS case. The curator acts only after independent evaluation; orchestration and numerical testing are separate from these model-agent roles.}
\begin{tabular}{@{}>{\raggedright\arraybackslash}p{\dimexpr 0.25\linewidth-1.333333\tabcolsep\relax}>{\raggedright\arraybackslash}p{\dimexpr 0.35\linewidth-1.333333\tabcolsep\relax}>{\raggedright\arraybackslash}p{\dimexpr 0.4\linewidth-1.333333\tabcolsep\relax}@{}}
\toprule
\textbf{Agent role} & \textbf{Contribution} & \textbf{Evaluation or retained evidence} \\
\midrule
RepositoryAgent & Generated and revised the source-to-JAX translation. & Candidate versions and numerical comparisons. \\
\arrayrulecolor{black!25}\specialrule{0.3pt}{4pt}{4pt}\arrayrulecolor{black}
ValidationAgent & Examined boundary and numerical risks. & Critique preserved with the generated code. \\
\arrayrulecolor{black!25}\specialrule{0.3pt}{4pt}{4pt}\arrayrulecolor{black}
AdversarialAgent & Challenged indexing assumptions and proposed counterexamples. & Critique preserved; tests executed separately. \\
\arrayrulecolor{black!25}\specialrule{0.3pt}{4pt}{4pt}\arrayrulecolor{black}
PerformanceAgent & Interpreted measured baseline timings. & Profile and bounded optimization hypothesis. \\
\arrayrulecolor{black!25}\specialrule{0.3pt}{4pt}{4pt}\arrayrulecolor{black}
AccelerationAgent & Proposed a distinct performance revision. & Independent numerical and paired timing results. \\
\arrayrulecolor{black!25}\specialrule{0.3pt}{4pt}{4pt}\arrayrulecolor{black}
EvidenceCuratorAgent & Proposed a precision lesson after completion. & Cited, staged guidance awaiting human review and paired-replay qualification. \\
\bottomrule
\end{tabular}
\end{table*}

\subsection*{S8.2 Lessons and the qualification pathway}\label{s8.2-lessons-and-the-qualification-pathway}

The curator reads selected completed evidence and drafts a narrowly scoped lesson for a named future role. The pathway is meant to capture lessons such as a precision rule found in one Fortran-to-JAX translation, a boundary-condition counterexample that could improve a later validator, and a failed performance hypothesis that could refine an acceleration agent\textquotesingle s strategy.

Table S7 sets out the stages a lesson passes before it can load as advisory guidance. The software implements citation checks, approval, receipt-based paired-replay qualification, and versioned guidance injection.

\begin{table*}[t]
\centering
\small
\caption{Stages of the qualification pathway.}
\begin{tabular}{@{}>{\raggedright\arraybackslash}p{\dimexpr 0.14\linewidth-1.0\tabcolsep\relax}>{\raggedright\arraybackslash}p{\dimexpr 0.86\linewidth-1.0\tabcolsep\relax}@{}}
\toprule
\textbf{Stage} & \textbf{Requirement} \\
\midrule
Evidence & The lesson cites evidence already in the immutable, hash-verified run record, states where it applies, and states what the evidence does not establish \\
\arrayrulecolor{black!25}\specialrule{0.3pt}{4pt}{4pt}\arrayrulecolor{black}
Review & A person approves the lesson's scope or rejects it; approval alone does not activate it \\
\arrayrulecolor{black!25}\specialrule{0.3pt}{4pt}{4pt}\arrayrulecolor{black}
Replay & Paired baseline and guided replays on at least two distinct source tasks outside the lesson's origin, with matched model and evaluation policy within each pair \\
\arrayrulecolor{black!25}\specialrule{0.3pt}{4pt}{4pt}\arrayrulecolor{black}
Outcome & No acceptance regression, at least one improvement, and a bound on additional model calls \\
\arrayrulecolor{black!25}\specialrule{0.3pt}{4pt}{4pt}\arrayrulecolor{black}
Use & Only a qualified, versioned lesson loads as advisory guidance in a later run; scientific acceptance criteria remain unchanged \\
\arrayrulecolor{black!25}\specialrule{0.3pt}{4pt}{4pt}\arrayrulecolor{black}
Gate limit & The gate verifies supplied replay receipts and hashes, not the scientific independence or representativeness of the chosen tasks \\
\bottomrule
\end{tabular}
\end{table*}

The staged precision lesson remains staged for human review. Approving and replay-qualifying it, and evaluating the benefit it can provide in later translations, are the focus of future work.

\subsection*{S8.3 An early guidance test}\label{s8.3-an-early-guidance-test}

Main text Section \ref{main:lesson-results} summarizes a narrower test of whether a lesson, once supplied as guidance, changes what a later agent does. During execution of a JAX translation of steepz, a Python environment built from one of two available interpreters could not import JAX because a required shared library was inaccessible; building it from the other interpreter, while retaining the same Fortran compiler, resolved the fault. An agent generated a setup lesson describing the fix. It was not produced by the EvidenceCuratorAgent and did not pass through the qualification gate.

The lesson was then tested on a different routine, copy\_corners. Every arm received the same previously accepted JAX code, the same two interpreter choices, the same two-call limit, and a fresh environment, so the test isolates the execution step rather than translation. A NOOA agent selected the interpreter, and a deterministic executor ran the code and compared it with compiled Fortran. A neutral reminder served as a control. Each arm ran three times in rotated order; a preliminary set of three runs preceded these repeats and is not counted (Table S8).

Each counted run passed all 24 held-out routine-level cases with zero maximum absolute difference from compiled Fortran. In every unguided and neutral-reminder run, the agent chose the failing interpreter first, read the error, switched interpreters, and succeeded on its second call. In every guided run it chose the working interpreter at once. Relative to no guidance, the lesson removed three failed setup attempts, halved model calls, and reduced reported tokens by 52.4\%. Because the neutral reminder produced no change, the observed gain is consistent with a benefit from the lesson\textquotesingle s specific content. All runs used one target, one system image, and one model, and the test ran outside the state-machine orchestrator. A full source-to-executable, orchestrated transfer study is the natural next step.

\begin{table*}[t]
\centering
\small
\caption{Execution of a fixed copy\_corners translation with and without a setup lesson. Three counted runs per arm; model calls, reported tokens, and failed setups are totals per arm.}
\begin{tabular}{@{}>{\raggedright\arraybackslash}p{\dimexpr 0.2\textwidth-1.6\tabcolsep\relax}>{\raggedright\arraybackslash}p{\dimexpr 0.2\textwidth-1.6\tabcolsep\relax}>{\raggedright\arraybackslash}p{\dimexpr 0.2\textwidth-1.6\tabcolsep\relax}>{\raggedright\arraybackslash}p{\dimexpr 0.2\textwidth-1.6\tabcolsep\relax}>{\raggedright\arraybackslash}p{\dimexpr 0.2\textwidth-1.6\tabcolsep\relax}@{}}
\toprule
\textbf{Guidance} & \textbf{Runs passing held-out evaluation} & \textbf{Model calls} & \textbf{Reported tokens} & \textbf{Failed setups} \\
\midrule
None & 3/3 runs & 6 & 61,340 & 3 \\
Neutral reminder & 3/3 runs & 6 & 61,926 & 3 \\
Setup lesson & 3/3 runs & 3 & 29,190 & 0 \\
\bottomrule
\end{tabular}
\end{table*}

\section*{S9. Practical lessons}\label{s9.-practical-lessons}

Main text Section \ref{main:performance-results} states one of these lessons, that physical invariants and reference comparison catch different defects; this section gives all four lessons the study offers other modeling teams, with the evidence each rests on.

\emph{Executed evidence helps only if the next agent can read it.} In the first repair study, a tool enforced a constraint that the agent-visible schema did not state, and failed tests did not report the inputs that produced them (Section S6.2). Complete tool contracts are therefore a prerequisite for any fair comparison of specialist roles.

\emph{Change one interface element at a time.} Simultaneous changes prevent attributing a gain to any single fix (Section S6.3), so interface corrections in agent workflows should be introduced and tested one at a time.

\emph{Pair invariants with reference comparison.} Each catches what the other misses. A defective translation can pass every conservation and constant-field check (Sections S5.3 and S6.4), because in periodic finite-volume transport flux errors can leave the global budget intact, and only comparison with the reference exposes it. A reference comparison, in turn, preserves any defect already in the source, so independently defined checks stay necessary. Neither establishes model-level behavior, which climate modeling tests with ensembles [2]. Formal specification [23] offers a further independent check.

\emph{Separate evaluation artifacts from translation errors.} Many reported translation failures come from build flags and environments, not logic [24]. Record the reference build with each result, and audit timeouts and other infrastructure failures before counting them as translation failures (Section S5.1). The setup lesson in Section S8.3 arose from such a failure: the environment, not the translation, caused the failed setups.

\section*{Software, evidence, and reproducibility}\label{software-evidence-and-reproducibility}

The ATOM-Translate implementation and associated experimental artifacts are maintained in \url{https://github.com/NexusATOM/nexus-atom-translate} and \url{https://github.com/NexusATOM/nexus-atom-geos}. The archived software snapshots are ATOM-Translate version
0.1.0 [29] and nexus-atom-geos version
0.2.0 [30]. Experiment-specific revisions and
artifact identifiers are documented in the reproduction
guide. The underlying state-machine orchestration
implementation is maintained separately and is not included
in these releases. However, the agent roles, workflow definitions, and validation protocols that comprise ATOM-Translate are designed to be independent of the underlying LLM harness. This architectural separation enables the adaptation of ATOM-Translate to alternative orchestration frameworks and model providers without requiring the specific orchestration implementation used in this study.

The reproduction guide covers four levels: checking retained evidence without inference, running the offline orchestration example, replaying fixed candidates, and starting a new model-generated translation. The GEOS operator tutorial documents the last, including manual candidate inspection, exact agent-method attribution, export, and visualization. A separate getting-started tutorial shows how collaborators can bind their own GEOS checkout and run source-grounded agents without the orchestrator. The offline orchestration example requires access to the
separately maintained orchestration implementation.
Fixed-candidate replay requires the documented numerical
environment, while fresh translation additionally requires
a configured inference provider.
\clearpage
\end{document}